\documentclass{article}

\usepackage{iclr2027_conference,times}
\usepackage{url}
\usepackage{algorithm}
\usepackage{algpseudocode}
\usepackage{amsmath,amssymb,mathtools}
\usepackage{amsthm}
\newtheorem{proposition}{Proposition}
\usepackage{booktabs}
\usepackage{array}
\usepackage{enumitem}
\usepackage{microtype}
\usepackage{xcolor}
\usepackage{graphicx}
\usepackage{placeins}
\usepackage{etoolbox}\AtBeginEnvironment{table}{\setlength{\belowcaptionskip}{8pt}}
\usepackage{hyperref}

\hypersetup{
 colorlinks=true,
 linkcolor=blue!50!black,
 citecolor=blue!50!black,
 urlcolor=blue!50!black
}

\newcommand{\method}{PVD} %
\newcommand{\daggerbase}{DAgger}
\newcommand{\eightpt}{eight-point control}
\newcommand{\veltgt}{interpolant-velocity control}
\newcommand{\frozenctl}{frozen-rollout control}

\newcommand{\teacherbc}{teacher-rollout BC}
\newcommand{\Eightpt}{Eight-point control}
\newcommand{\Veltgt}{Interpolant-velocity control}
\newcommand{\Frozenctl}{Frozen-rollout control}
\newcommand{\Twostep}{Two-step-solver pair}
\newcommand{\successonce}{\texttt{success\_once}}
\newcommand{\successend}{\texttt{success\_at\_end}}

\title{Outcome or Process? Rethinking Supervision for Flow-Matching VLA Policies}
\author{Zesen Wang$^{1}$\quad Ruixiao Zhu$^{2}$\quad Wei Chen$^{2}$\quad Ruihao Xiao$^{2}$\quad Xinhai Sun$^{2,3}$\thanks{Corresponding author: \texttt{sun.xinhai@synthoid.ai}.}\\
$^{1}$University of Pennsylvania\\
$^{2}$Saisuode (Shanghai) Intelligent Technology Co., Ltd.\ (Synthoid.ai)\\
$^{3}$Politecnico di Milano\\
\texttt{wang2003@engineering.upenn.edu}}
\date{}

\iclrfinalcopy
\begin{document}
\raggedbottom
\maketitle
\lhead{Preprint}

\begin{abstract}
Flow-matching vision-language-action (VLA) policies generate actions through a solver trajectory, repeatedly evaluating a conditional velocity field at its intermediate states. This raises a fundamental question for policy distillation: should a student imitate a sampled teacher action, or the field that generates it? Distilling the teacher’s final action chunk yields conditional flow-matching targets, but a single action chunk does not uniquely specify the teacher’s local field or its intermediate computation. We study this choice with Path-wise Velocity Distillation (PVD), which regresses the frozen teacher’s velocity at detached states along the student’s own solver trajectory. Under matched teacher--student checkpoints and training exposure, PVD outperforms DAgger with action-chunk labels by 9.9 and 10.1 percentage points on ManiSkill at four- and eight-step deployment, 12.0 points on Meta-World, and 0.180 subtasks per chain on CALVIN. A one-seed ManiSkill ablation attributes more of the gain to direct teacher-velocity targets than to placing them on the student’s solver trajectory. The method fails when trained and deployed at two solver steps. Under this matched setup, velocity labels on the student’s own solver states yield better students than action-chunk labels.
\end{abstract}

\section{Introduction}

Vision-language-action (VLA) policies increasingly adopt language-model post-training: a model pretrained on broad robot data is adapted to downstream tasks \citep{black2025pi05,black2025pi0}, typically through supervised fine-tuning or reinforcement learning \citep{li2025vlasurvey,chen2026pirl,lu2025vlarl,tan2025riptvla,liu2026tempo}. A newer paradigm uses a frozen teacher to supervise the student's own rollouts \citep{zhong2026vlaopd}. This extends DAgger's expert labeling of learner-visited states \citep{ross2011dagger} and language-model on-policy distillation, where the teacher scores student-generated tokens \citep{agarwal2024gkd,yang2025qwen3,kimiteam2026kimik3}. VLA-OPD retains token-level labels for tokenized actions \citep{zhong2026vlaopd}, but many VLAs use flow-matching action heads \citep{black2025pi0,nvidia2025groot,shukor2025smolvla}, leaving what the teacher should label unresolved.

A flow-matching head generates an action chunk by integrating a velocity field through intermediate solver states \citep{lipman2023flowmatching}. At a student-visited observation, a frozen teacher can either return its final action chunk, as in DAgger \citep{ross2011dagger}, or provide velocities along the student's solver trajectory, as in flow distillation for image generators \citep{chen2026piflow,fang2026flowopd,li2026diffusionopd}.

The distinction is deeper than supervision density. A finished action chunk is the integrated outcome of the teacher's computation; a velocity query exposes the teacher's local response to an observation, an action candidate, and a solver time. Path-wise Velocity Distillation (\method{}) asks the student to match the teacher's returned velocities at the states the student's own solver visits.

Robot distillation work supervises students with joint video and action targets \citep{yang2026wamopd}, adversarial and action-target channels \citep{wan2026faopd}, or teacher-trajectory imitation \citep{jeon2026shallowpi}. Concurrent work compares velocity-type and endpoint targets when consolidating several specialists into one student \citep{ni2026mtopdvla,lv2026vlamopd}. Here we hold a single teacher, student, and training protocol fixed, compare the velocity label with DAgger's action-chunk label, and decompose the difference into its ingredients. We find that direct velocity supervision performs better than action-chunk labels on all three benchmarks and in every seed on the primary metric, by about ten success-rate points on ManiSkill and twelve on Meta-World; on CALVIN ABC-D, the velocity-supervised student is numerically comparable to the frozen teacher in completed subtasks.

Our teachers are public RL-tuned $\pi_{0.5}$ checkpoints, paired with public SFT Bases \citep{black2025pi05,chen2026pirl,yu2025rlinf}. By design, teacher and student share one architecture and size, including the flow-matching action expert, and the student starts from the Base paired with each teacher. Under \method{}, the student acts and runs its solver, while the teacher supplies batched velocities at every solver state (Figure~\ref{fig:method-interface}). The \daggerbase{} baseline shares the teacher, initialization, collection schedule, and training exposure; only the target source, supervision density, and query-state location differ, as examined in Section~\ref{sec:m8}.

We make three contributions:

\begin{enumerate}[leftmargin=*,itemsep=0pt,topsep=2pt]
\item \textbf{A matched comparison of two teacher labels.}
We ask which label a frozen teacher should give at a student-visited observation: its finished action chunk, or its velocity at the states the student's own solver visits. Both labels train a velocity predictor; only the second supplies the teacher's response at the queried state (Section~\ref{sec:contract}).

\item \textbf{Consistent gains and a one-seed decomposition.}
Across three architecture-matched teacher--student pairs, direct velocity supervision improves downstream behavior over action-chunk labels. A one-seed ManiSkill ablation varies supervision density, target source, and query-state location in sequence. The switch to teacher-velocity targets accounts for more of the gain than placing the queries on the student's solver trajectory. 

\item \textbf{A supervision analysis.}
Action-chunk targets identify the linear-interpolant field of the teacher's action distribution over the rollout noise and are one-sample estimates of it. Velocity targets identify the teacher's own field at the queried states with no sampling noise, and a student with zero velocity loss reproduces the teacher's solver states (Section~\ref{sec:identify}). Solver-step results locate where the measured advantage holds (Section~\ref{sec:solver}).
\end{enumerate}

\section{Related Work}
DAgger asks an expert to label the states the learner visits, which mitigates covariate shift \citep{ross2011dagger}; DART instead injects noise into the expert's demonstrations \citep{laskey2017dart}. DAgger fixes where the label is taken, not what it is. AggreVaTe changes the label from an action to the expert's cost-to-go \citep{ross2014aggrevate,sun2017aggrevated}. A gate can decide when the expert is asked \citep{kelly2018hgdagger,hoque2021thriftydagger,lee2025diffdagger}. A person's correction can enter a flow-matching policy as a residual velocity or an initial-noise target \citep{welte2026flowcorrect,murray2026flowdagger,lu2026unisteer}. These works motivate learner-state coverage and human intervention, but do not settle which model-level response a frozen flow teacher should provide at an internal solver query.

The expert can also be a trained policy. Policy distillation and its robot successors train the student on the teacher's outputs \citep{rusu2015policydistillation,chen2019lbc,xu2024rldg,shi2026vladistill,wan2026faopd}. On-policy distillation of language models matches the teacher's token distribution on the student's own sequences \citep{agarwal2024gkd}. VLA-OPD keeps this match, since its VLA emits action tokens \citep{zhong2026vlaopd}. A deterministic flow-matching head, as used here, exposes no tractable token-like likelihood \citep{chen2026pirl}. WAM-OPD instead labels the student with the teacher's video and action targets \citep{yang2026wamopd}.

Early few-step distillation took its targets from teacher sampling trajectories or reflow noise--sample pairs \citep{salimans2022progressive,liu2022rectifiedflow}. Score distillation uses the teacher's score at noised versions of the student's own samples, with different objectives \citep{poole2022dreamfusion,luo2023diffinstruct,yin2023dmd}. $\pi$-Flow regresses the student onto the teacher's velocity at the student's own sampling states with an $\ell_2$ loss \citep{chen2026piflow}. Later work derives related objectives from KL formulations and varies the queried states and the target \citep{fang2026flowopd,li2026diffusionopd,zhou2026danceopd,wei2026stepopd}. FlowCTS matches student and reference trajectories started from student-visited states \citep{ye2026flowcts}. None of these students acts in an environment. In robotics, distillation has reduced sampling cost with consistency and distribution-matching objectives \citep{prasad2024consistencypolicy,wang2024onedp}, and SnapFlow uses self-derived shortcut-velocity targets for one-step VLA generation \citep{luan2026snapflow}. Shallow-$\pi$ distills a flow-based VLA into a shallower network, and its ablations include teacher-trajectory imitation \citep{jeon2026shallowpi}. \citet{wan2026faopd} distill robot policies on-policy from an expressive teacher, with an action-target channel beside an adversarial one. Trajectory-consistent flow matching aligns pointwise velocity training with integrated inference in robot policies, without a teacher \citep{ahmed2026tcfm}. In machine translation, ImitKD compares distillation variants that differ in the source of the training states and in the token-level loss \citep{lin2020imitkd}; Section~\ref{sec:m8} separates analogous factors for a flow-matching policy.

\paragraph{Concurrent work.}
Two concurrent preprints supervise flow-based VLA students with teacher signals at intermediate generation states. \citet{ni2026mtopdvla} regress frozen teachers' velocities at the student's own environment contexts and flow states, a loss that coincides with Eq.~(3); \citet{lv2026vlamopd} use per-step transition targets at the student's intermediate ODE states, with an optional reference-policy term for retention. All three works build on velocity regression from flow distillation \citep{chen2026piflow,fang2026flowopd,li2026diffusionopd}. Both preprints consolidate several task or domain specialists into one shared student and compare against endpoint action distillation; \citet{ni2026mtopdvla} also compare teacher-rollout training with the same velocity loss, without separating the environment-level and solver-level sources. We instead fix one architecture-matched teacher--student pair per benchmark and compare the velocity label with DAgger's action-chunk label, which the student fits by conditional flow matching (Eq.~(2)). One-factor ablations separate supervision density, target source, and query-state location, and a frozen-rollout control removes online collection (Section~\ref{sec:m8}). We also state what each label identifies: the action-chunk target identifies the linear-interpolant field of the teacher's action distribution rather than the teacher's own field (Eq.~\eqref{eq:ustar}), and we report where the velocity label fails, at two solver steps (Section~\ref{sec:solver}). The works are complementary: the preprints address multi-specialist consolidation, ours the choice of label for a single teacher.

\section{Method}
\subsection[Setting: Flow-Matching Action Generation and the Two Checkpoints]{Setting: Flow-Matching Action Generation and the Two Checkpoints}
A frozen teacher supervises a flow-matching student on the rollouts the student itself produces, and the question is what the teacher should label. For a flow-matching head the label can be placed at two points, the finished action chunk or the intermediate states of the solver run that produces it. Every policy in this paper is a $\pi_{0.5}$-class vision-language-action policy \citep{black2025pi05}. A vision-language backbone feeds a flow-matching action expert, which generates an action chunk. The observation $o$ consists of camera images, the language instruction, and the robot's proprioceptive state. Let $x$ denote the action-chunk variable, a matrix of $H$ future actions of dimension $D$. Appendix~\ref{app:settings} lists $H$ and $D$ for each benchmark. A policy with parameters $\theta$ represents a conditional velocity field $v_\theta(o,x,\tau)$, where $\tau$ is the solver time. The solver starts from a noise sample $x_0\sim\mathcal{N}(0,I)$. The action chunk is generated by solver steps on a uniform grid $0=\tau_0<\cdots<\tau_K=1$, as in $\pi_0$ \citep{black2025pi0},
\begin{equation}
x_{k+1}=x_k+\Delta\tau_k v_\theta(o,x_k,\tau_k),
\qquad \Delta\tau_k=\tau_{k+1}-\tau_k.
\end{equation}
The sequence $x_0,\dots,x_K$ is the solver trajectory, and $K$ is the number of solver steps. The executed actions are read from the final solver state $x_K$ by undoing the action normalization and keeping the executed prefix (Appendix~\ref{app:settings}).

Each benchmark has a public supervised-fine-tuned checkpoint, the Base, released with RLinf \citep{yu2025rlinf}. The teacher is the RL-tuned checkpoint released alongside it \citep{chen2026pirl}. The student starts from the Base. The teacher and student share one architecture and size. This pairing is fixed by design so that the two procedures differ in the label alone and the student’s solver states begin where the teacher was trained to answer. Training uses eight solver steps on ManiSkill and CALVIN and five on Meta-World.

\subsection[The Shared Loop and the Two Labels]{The Shared Loop and the Two Labels}
\label{sec:method}
\label{sec:contract}
\begin{figure}[!htb]
\centering
\includegraphics[width=\linewidth]{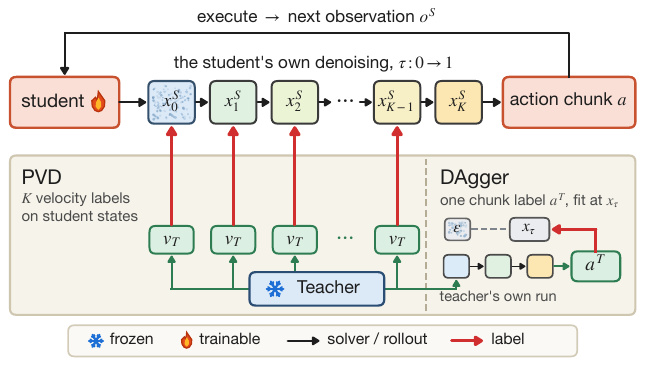}
\caption{Same frozen teacher, same on-policy loop, two places for the label. Top: the student generates each action chunk by denoising on its own solver trajectory, $x_0^S\to\dots\to x_K^S$, executes the chunk, and the next observation $o^S$ comes from its own rollout. Bottom: the teacher can label that chunk in one of two ways. Under \daggerbase{} (right), the teacher runs its own solver and hands back one finished chunk $a^T$, which supervises the student at a conditional flow-matching interpolant $x_\tau$ between independent noise $\varepsilon$ and $a^T$. Under \method{} (left), the teacher is queried at each of the student's own states $(o^S,x_k^S,\tau_k)$ and returns $K$ velocity labels $v_T$ along the solver trajectory; no teacher solver is run.}
\label{fig:method-interface}
\end{figure}

Both procedures run the same loop. The student acts in the environment with its current parameters. For each action chunk it records the observation $o^S$, runs its own solver from the rollout noise, and executes the resulting chunk. In training, the rollout noise is one fixed vector for every chunk on ManiSkill and a Gaussian draw seeded per update on Meta-World and CALVIN; evaluation draws Gaussian noise (Table~\ref{tab:settings}). The frozen teacher then labels that chunk in one of two forms, and we name the two procedures by their label. Under \daggerbase{} the label is the teacher's own finished action chunk. Under \method{} it is the teacher's velocity at each of the student's intermediate solver states (Figure~\ref{fig:method-interface}). Regressing this label is the $\ell_2$ velocity imitation of $\pi$-Flow \citep{chen2026piflow}; here the queried states are the student's own detached solver states on a fixed uniform grid, the teacher is a same-size RL-tuned checkpoint of the same architecture, and the student's chunk is executed in the environment. Both procedures follow \citet{ross2011dagger} in that the expert labels the states the current student visits, with $\beta=0$ and each chunk used once.

Under \daggerbase{}, the teacher starts from the student's rollout noise, runs its deterministic $K$-step solver, and returns the finished action chunk $a^T$; over that noise, $a^T$ has distribution $p_T(\cdot\mid o^S)$, the teacher's action distribution on Meta-World and CALVIN and a point mass on ManiSkill, where $a^T$ is a deterministic function of $o^S$. The teacher's information originates in this action chunk, but the student is trained by conditional flow matching rather than by an end-to-end loss between the student's and the teacher's finished action chunks. With one Gaussian sample $x_0$, drawn independently of the rollout noise, and one interpolation coordinate $\tau$ per chunk, the student evaluates its velocity predictor at $x_\tau=(1-\tau)x_0+\tau a^T$ with target $a^T-x_0$,
\begin{equation}
\mathcal{L}_{\mathrm{DAgger}}=\left\|v_\phi(o^S,x_\tau,\tau)-(a^T-x_0)\right\|_2^2,
\qquad x_\tau=(1-\tau)\,x_0+\tau\,a^T,
\end{equation}
where $\tau$ follows the implemented schedule and $a^T$ is in the model's normalized action space (Appendix~\ref{app:settings}). The teacher solver is run once per chunk to produce this label.

Under \method{}, the student's current solver trajectory is sampled again as the student's parameters change. PVD queries the teacher velocity $v_T(o^S,x_k^S,\tau_k)$ at each of the $K$ student-generated solver states and matches those values with a stop-gradient loss,
\begin{equation}
\mathcal{L}_{\mathrm{path}}=\frac{1}{K}\sum_{k=0}^{K-1}\left\|v_\phi(o^S,\operatorname{sg}[x_k^S],\tau_k)-\operatorname{sg}\!\left[v_T(o^S,x_k^S,\tau_k)\right]\right\|_2^2.
\end{equation}
At the current update, gradients pass through neither the sampled solver trajectory nor the frozen teacher.  Algorithm~\ref{alg:pathopd} in Appendix~\ref{app:settings} lists one training step.

The two objectives differ in three ingredients: (i) supervision density, (ii) target source, and (iii) query-state location. Section~\ref{sec:m8} isolates them one at a time in the available seed-0 ablations. In the main comparison, both procedures make $K$ teacher network evaluations (NFE) per chunk; \method{} batches its queries, which lowers only the number of executed calls (Section~\ref{sec:solver}).

\subsection[What the Two Labels Identify]{What the Two Labels Identify}
\label{sec:identify}

\textbf{Identification.} Over functions of $(o,x,\tau)$, the population minimizer of $\mathcal{L}_{\mathrm{DAgger}}$ is the conditional mean of its target. For $\tau<1$,
\begin{equation}
u^\star(o,x,\tau)=\mathbb{E}\big[a^T-x_0\,\big|\,x_\tau=x,\,o\big]
=\frac{\mathbb{E}_{a\sim p_T(\cdot\mid o)}\big[w_\tau(x,a)\,(a-x)\big]}{(1-\tau)\,\mathbb{E}_{a\sim p_T(\cdot\mid o)}\big[w_\tau(x,a)\big]},
\label{eq:ustar}
\end{equation}
with $w_\tau(x,a)=\exp\!\big(-\|x-\tau a\|_2^2/(2(1-\tau)^2)\big)$. This is the marginal velocity field of the linear interpolant between $\mathcal{N}(0,I)$ and $p_T(\cdot\mid o)$ under independent coupling \citep{lipman2023flowmatching,liu2022rectifiedflow}. Its flow carries $\mathcal{N}(0,I)$ to $p_T(\cdot\mid o)$. The field itself equals $v_T$ only if $v_T$ is already this field for the teacher's own samples. $\mathcal{L}_{\mathrm{path}}$ is zero exactly when $v_\phi=v_T$ at every queried state, so its minimizer is $v_T$ itself there. Run with a $K$-step solver, a student follows the field it is trained on: the DAgger student is pulled toward the flow of $u^\star$, and, by induction on $k$, a student with zero path loss reproduces the teacher's solver states $x^T_k$ from the same noise.

\textbf{Estimation.} With one $(x_0,\tau)$ per chunk, the DAgger target $a^T-x_0$ is an unbiased one-sample estimate of $u^\star(o^S,x_\tau,\tau)$ with conditional variance $\mathrm{Var}[a^T-x_0\mid x_\tau,o^S]$. At $\tau=0$ we have $x_\tau=x_0$, and this variance is $\mathrm{Var}[a^T\mid o^S]$, the full spread of $p_T(\cdot\mid o^S)$; the implemented schedule has its highest density at $\tau=0$ and draws about two thirds of its $\tau$ below $1/2$. The PVD target $v_T(o^S,x^S_k,\tau_k)$ is a deterministic function of the query and has conditional variance zero. On ManiSkill, $p_T(\cdot\mid o^S)$ is a point mass at $a^T$, so $u^\star(o^S,x,\tau)=(a^T-x)/(1-\tau)$, the DAgger target also has conditional variance zero, and the target switch in Section~\ref{sec:m8} changes identification only. On Meta-World and CALVIN the two labels differ in identification and variance together. A control that separates them there would replace both expectations in \eqref{eq:ustar} with averages over $M$ teacher samples per query; the resulting target has limit $u^\star$, and its variance vanishes as $M$ grows. On ManiSkill every teacher sample is $a^T$, so this control reduces to \daggerbase{}.

\textbf{Solver grid.} Write $r_k=(v_\phi-v_T)(o^S,x^S_k,\tau_k)$, so $\mathcal{L}_{\mathrm{path}}=\frac1K\sum_k\|r_k\|_2^2$. From shared noise, the student's state after the first step departs from the teacher's by $x^S_1-x^T_1=\frac1K r_0$. With a finer grid, the first query after the noise lies closer to the teacher's solver trajectory; at $K=2$ the single interior query sits at $\tau=1/2$, a distance $\frac12\|r_0\|_2$ from the teacher's solver state (Section~\ref{sec:solver}).

\textbf{Remark.} Proposition~\ref{prop:local} (Appendix~\ref{app:proof}) bounds the discrepancy between the coupled final solver states, $\|x^S_K-x^T_K\|_2$, by the residuals along the student's solver trajectory under an $L$-Lipschitz teacher field. The converse fails: agreement of the final action chunks leaves the intermediate states free. The velocity label ties the student's intermediate solver states to the teacher's, and the action-chunk label does not.

\FloatBarrier
\section{Experiments}
\label{sec:experiments}
\subsection{Setup}

\textbf{Benchmarks and models.} ManiSkill-25 Main is 25 object-to-plate pick-and-place variants on ManiSkill3 \citep{tao2024maniskill3}, evaluated on 320 fixed resets. CALVIN ABC-D is evaluated on 1,000 five-subtask language chains of the official D split \citep{mees2022calvin}. Meta-World MT50 is 50 manipulation tasks with ten variants each \citep{yu2019metaworld}, evaluated on 500 paired episodes. Each benchmark has its own public RLinf $\pi_{0.5}$ supervised-fine-tuned Base and RL-tuned FlowSDE teacher \citep{black2025pi05,chen2026pirl,yu2025rlinf}, and the three pairs are independent. Table~\ref{tab:settings} in Appendix~\ref{app:settings} lists all settings.

\textbf{Training protocol.}\label{sec:protocol} Both students share the frozen Base and teacher and act with their own current policy, so they visit different states once their parameters diverge. Each student trains with global batch size 8. Exposure, the matched unit, is 80,000 newly collected chunks per student, each used once, and 10,000 AdamW updates. Action format, normalization, trainable parameters (the action expert only), checkpoint cadence, and evaluation set are shared. Compute is reported as a cost in Section~\ref{sec:solver} and Appendix~\ref{app:resources}. All runs use one eight-GPU node.

\textbf{Metrics and uncertainty.} ManiSkill reports \successonce{} (success at any step) and, secondarily, \successend{} (success at the final step). CALVIN reports mean successful chain length and completion rates for one to five consecutive subtasks; Meta-World reports success rate. Students are deployed at their training step count and, on ManiSkill, also at four steps. Base and teacher are single frozen models. The main comparison reports per-seed effects, their mean, sample SD, and an exploratory 95\% seed-level $t$ interval, using three seeds on ManiSkill and CALVIN and two on Meta-World (where SD is descriptive only). Unless noted, ablations, controls, and solver-step experiments use ManiSkill seed 0, and student results are measured at 80k chunks. Differences use unrounded success counts and may differ by 0.1 from rounded table entries.

\subsection[\method{} versus \daggerbase{} on Three Benchmarks]{\method{} versus \daggerbase{} on Three Benchmarks}
\label{sec:main}

On ManiSkill, \method{} leads \daggerbase{} by $+9.9$ and $+10.1$ points at four- and eight-step deployment, averaged over three seeds (Table~\ref{tab:main}, Figure~\ref{fig:seed-effects} in Appendix~\ref{app:extra}). \method{} leads in every seed at both deployment step counts, and the smallest single-seed difference is $+7.8$ points. Both seed-level 95\% intervals exclude zero (Table~\ref{tab:absolute} in Appendix~\ref{app:extra}). Averaged over the five checkpoints of each run, the three-seed gap is $+10.4 \pm 0.4$ points at four-step deployment and $+12.5 \pm 0.4$ at eight. The three-seed \method{} mean at four-step deployment, $85.7\%$, is 1.8 points below the frozen teacher's $87.5\%$. With each procedure at its best training step count in seed 0 (four steps for both) and both evaluated on the same node, the gap at four-step deployment is $+2.2$ points, $86.6\%$ against $84.4\%$ (Section~\ref{sec:solver}).

\begin{table}[!htb]
\centering
\footnotesize
\setlength{\tabcolsep}{2.5pt}
\caption{Both procedures run the same on-policy loop and differ in the label. Main result at 80k on ManiSkill and Meta-World MT50. Students are trained at eight solver steps on ManiSkill and five on Meta-World. ManiSkill cells are success rate on the original 320-reset evaluation set at four- and eight-step deployment. Meta-World cells are success rate over 500 paired episodes at five steps. Student rows are mean $\pm$ SD over three training seeds on ManiSkill and over two on Meta-World, where the SD is descriptive. The Difference row is the mean $\pm$ SD of the per-seed differences. Base and teacher are single frozen models. The ManiSkill teacher's eight-step value was measured later on the same set, where a repeat of the four-step evaluation gave 279/320 ($87.2\%$) against the original 280/320. Best student in bold. Per-seed ManiSkill differences are in Table~\ref{tab:absolute}. CALVIN is in Table~\ref{tab:calvin-main}.}
\label{tab:main}
\begin{tabular}{@{}lrrr@{}}
\toprule
& \multicolumn{2}{c}{ManiSkill, trained at 8 steps} & \multicolumn{1}{c}{Meta-World, trained at 5}\\
\cmidrule(lr){2-3}\cmidrule(lr){4-4}
Variant & Deployed at 4 & Deployed at 8 & Deployed at 5\\
\midrule
Base & $60.9$ & $53.8$ & $55.0$\\
\daggerbase{} & $75.8 \pm 2.1$ & $72.7 \pm 2.1$ & $60.7 \pm 6.4$\\
\method{} & $\mathbf{85.7 \pm 1.2}$ & $\mathbf{82.8 \pm 0.3}$ & $\mathbf{72.7 \pm 3.3}$\\
Difference & $+9.9 \pm 2.6$ & $+10.1 \pm 1.8$ & $+12.0 \pm 3.1$\\
\midrule
teacher & $87.5$ & $84.4$ & $76.4$\\
\bottomrule
\end{tabular}
\end{table}

\label{sec:metaworld}
On Meta-World MT50, with both students trained and deployed at five solver steps, \method{} leads \daggerbase{} by $+12.0$ points over two seeds (Table~\ref{tab:main}). The per-seed gains are $+9.8$ and $+14.2$ points. \method{} improves 16 of 50 tasks in both seeds and is no worse on 39. One task regresses in both seeds, and two stay at zero for both students. A paired task-cluster bootstrap within each seed excludes zero, $[+4.4,+15.6]$ points in seed 0 and $[+8.0,+21.0]$ in seed 1. Of 1,000 paired episodes over both seeds, 179 succeed under \method{} alone and 59 under \daggerbase{} alone.

\label{sec:calvin}
On CALVIN ABC-D, a chain of five instructions ends at its first failure \citep{mees2022calvin}. \method{} leads \daggerbase{} in every seed, by $+0.180$ subtasks per chain on average (Table~\ref{tab:calvin-main}). The seed-level interval is $[+0.14,+0.22]$ (per-seed values in Table~\ref{tab:calvin} in Appendix~\ref{app:extra}). A paired sequence bootstrap within each seed excludes zero (seed-0 pairs in Table~\ref{tab:calvin-paired}). The mean per-position gain goes from $+1.6$ points for one subtask to $+5.4$ for all five (Figure~\ref{fig:calvin} in Appendix~\ref{app:extra}). In every seed, the five-subtask gain is at least three times the one-subtask gain. The three-seed \method{} mean of $4.479$ is numerically comparable to the frozen teacher's $4.474$, with every seed within $0.03$. Appendix~\ref{app:rollouts} has fourteen paired rollouts on the three benchmarks, including a seed-0 chain that \daggerbase{} fails at the first subtask and \method{} completes (Figure~\ref{fig:rollout-calvin}).

\begin{table}[!htb]
\centering
\footnotesize
\setlength{\tabcolsep}{4pt}
\caption{CALVIN ABC-D at 80k, official-D evaluation set of 1,000 five-subtask chains. Average number of subtasks completed in a row, and the rate of completing the first $n$ subtasks in a row for $n=1$ to $5$. Student rows are mean $\pm$ SD over three training seeds. The Difference row is the mean $\pm$ SD of the three per-seed differences. Base and teacher are single frozen models. Best student in bold. Per-seed values are in Table~\ref{tab:calvin} in Appendix~\ref{app:extra}.}
\label{tab:calvin-main}
\begin{tabular}{@{}lrrrrrr@{}}
\toprule
& & \multicolumn{5}{c}{Subtasks completed in a row, \%}\\
\cmidrule(lr){3-7}
Variant & Avg.\ length & 1 & 2 & 3 & 4 & 5\\
\midrule
Base & $3.746$ & $92.6$ & $82.7$ & $73.9$ & $67.0$ & $58.4$\\
\daggerbase{} & $4.299 \pm 0.010$ & $97.2 \pm 0.3$ & $92.4 \pm 0.3$ & $86.2 \pm 0.2$ & $80.7 \pm 0.4$ & $73.4 \pm 0.5$\\
\method{} & $\mathbf{4.479 \pm 0.025}$ & $\mathbf{98.8 \pm 0.2}$ & $\mathbf{95.0 \pm 0.5}$ & $\mathbf{90.1 \pm 0.7}$ & $\mathbf{85.2 \pm 0.9}$ & $\mathbf{78.8 \pm 0.3}$\\
Difference & $+0.180 \pm 0.016$ & $+1.6 \pm 0.2$ & $+2.6 \pm 0.4$ & $+3.9 \pm 0.5$ & $+4.5 \pm 1.0$ & $+5.4 \pm 0.4$\\
\midrule
teacher & $4.474$ & $98.7$ & $95.3$ & $90.0$ & $84.7$ & $78.7$\\
\bottomrule
\end{tabular}
\end{table}

On ManiSkill, the \successend{} difference follows the \successonce{} difference at eight-step deployment, $+10.0$ points, but is $-1.5$ at four, with an interval that crosses zero (Table~\ref{tab:absolute}). In the later teacher evaluations on one node, the teacher falls from $87.2\%$ \successonce{} to $62.8\%$ \successend{} at four steps, a loss of 24.4 points against 9.7 at eight, and both students exceed that \successend{} ($69.7\%$ for \daggerbase{}, $68.2\%$ for \method{}). On 320 held-out resets disjoint from the original set, the three-seed mean gain is $+9.9$ points at four steps and $+9.1$ at eight. On a stratified set of 1,024 fixed object, receptacle, and scene combinations, the three-seed mean gains are $+15.5$ and $+14.0$ (Figure~\ref{fig:evalsets-cost} in Appendix~\ref{app:extra}). An out-of-distribution evaluation follows the $\pi_{\mathrm{RL}}$ ManiSkill protocol \citep{chen2026pirl}, with seed-0 students, eight-step deployment, and one evaluation seed. Over its six test conditions (300 episodes), \method{} reaches $51.7\%$, \daggerbase{} $39.7\%$, the Base $29.3\%$, and the teacher $51.7\%$ (Table~\ref{tab:ood} in Appendix~\ref{app:extra}).

\subsection[One-Factor Ablations and Offline Controls]{One-Factor Ablations and Offline Controls}
\label{sec:m8}

The main comparison changes supervision density, teacher signal, and query states (Section~\ref{sec:method}). ManiSkill seed-0 controls vary these factors in sequence (Table~\ref{tab:chain}); all train from the Base with an eight-step solver and current-student rollouts. At 80k chunks, \method{} leads \daggerbase{} by $+12.8$ points at four-step deployment and $+12.2$ at eight. A 320-episode evaluation near 80\% success has a binomial standard error of about 2.2 points.

\begin{table}[!htb]
\centering
\footnotesize
\caption{ManiSkill seed-0 ablations at 80k. Each of rows two to four changes one factor from the row above; the second row also moves the interpolation times from the \daggerbase{} schedule to the solver grid $\tau_k=k/8$. Executed calls are per 80k chunks; \method{} batches its queries. GPU-h is the full 80k run on one node (Table~\ref{tab:resources}). The last row uses teacher-rollout observations. Best per deployment step count is bold.}
\label{tab:chain}
\setlength{\tabcolsep}{2.5pt}
\resizebox{\linewidth}{!}{%
\begin{tabular}{lcllrrrr}
\toprule
Variant & \shortstack[c]{Points\\per chunk} & Teacher signal & States & Executed calls & GPU-h & Deploy 4 & Deploy 8\\
\midrule
\daggerbase{} & 1 & action chunk & interpolant & 640k & 64.50 & $73.4$ & $70.3$\\
\Eightpt{} & 8 & action chunk & interpolant & 640k & 81.91 & $74.1$ & $76.3$\\
\Veltgt{} & 8 & velocity & interpolant & 720k & 82.07 & $81.9$ & $\mathbf{82.5}$\\
\method{} & 8 & velocity & solver trajectory & 80k, batched & 75.50 & $\mathbf{86.3}$ & $\mathbf{82.5}$\\
\midrule
\teacherbc{} & 1 & action chunk & interpolant & 640k & 65.60 & $77.5$ & $72.8$\\
\bottomrule
\end{tabular}
}
\end{table}
\textbf{Supervision density.}
The \eightpt{} retains the teacher's action-chunk label but evaluates its conditional flow-matching target at eight interpolant times per chunk, the solver-grid times $\tau_k=k/8$ of \method{}, rather than at one time drawn from the \daggerbase{} schedule. At 80k chunks, it exceeds \daggerbase{} by $+0.6$ points at four-step deployment and $+5.9$ at eight-step deployment. Across the five checkpoints, \method{} leads the \eightpt{} by an average of $+9.5$ points at four steps and $+7.6$ at eight (Figure~\ref{fig:controls} and Table~\ref{tab:controls} in Appendix~\ref{app:extra}). Additional queries of the action-chunk target can help, particularly at eight-step deployment, but do not close the gap to direct velocity supervision in this control.

\begin{figure}[!htb]
\centering
\includegraphics[width=\linewidth]{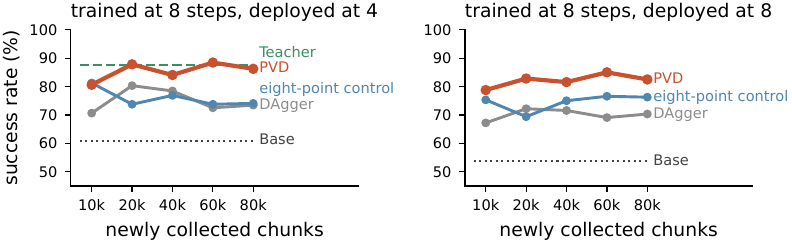}
\caption{Success rate over training for ManiSkill seed 0. All students train with eight solver steps and deploy with four (left) or eight (right). \method{} exceeds \daggerbase{} at every checkpoint. The \eightpt{} exceeds \method{} only at the first four-step-deployment checkpoint. The dashed line is the frozen teacher at four steps (its eight-step value is $84.4\%$, Table~\ref{tab:main}), and the dotted line is the untrained Base. The \veltgt{} was evaluated at 80k only (Table~\ref{tab:chain}).}
\label{fig:controls}
\end{figure}
\textbf{Teacher signal and query states.}
The \veltgt{} retains the eight interpolant queries of the \eightpt{} but replaces their action-chunk targets with direct evaluations of the teacher's velocity field. This change adds $+7.8$ points at four-step deployment and $+6.3$ at eight, accounting for more than half of the respective \daggerbase{}-to-\method{} gaps at 80k. The next change, from interpolant queries to the student's own solver states, adds $+4.4$ points at four-step deployment and none at eight; these two placement increments differ by about 1.5 standard errors. The target switch accounts for more of the gain than placement on the student's solver trajectory at both deployment step counts. At eight-step deployment, the $+6.3$-point target increment is numerically close to the $+5.9$-point density increment. The action-chunk target at the student's solver states was not evaluated.

Moving the velocity queries to the student's solver trajectory also removes the teacher's sequential solver run. Relative to the \veltgt{}, executed teacher calls fall from 720,000 to 80,000 batched calls, and full-node training cost falls by 8\%, from 82.07 to 75.50 GPU-hours (Table~\ref{tab:chain}).

\textbf{Online collection.}
The \frozenctl{} trains both students on the same buffer of 20,000 observations collected by the frozen Base, so neither training procedure collects new observations with its updated student. At 20k, \method{} leads \daggerbase{} by $+7.8$ points at four-step deployment and $+15.6$ at eight (Table~\ref{tab:controls} in Appendix~\ref{app:extra}). The corresponding leads under online collection at that checkpoint are $+7.5$ and $+10.6$ points (Table~\ref{tab:ckpt-cost} in Appendix~\ref{app:resources}). Here the advantage does not require online collection. 

\textbf{The teacher's own rollout states.}
The \teacherbc{} trains a student from the Base offline on observations generated by the teacher, labeled with the teacher's final action chunk. It reaches $77.5\%$ at four-step deployment and $72.8\%$ at eight, compared with $73.4\%$ and $70.3\%$ for \daggerbase{} (Table~\ref{tab:chain}). Under this seed-0 action-chunk comparison, collecting observations with the current student provides no measured advantage over using teacher-rollout observations. \method{} still exceeds the \teacherbc{} by $+8.8$ and $+9.7$ points at four and eight steps. Together with the \frozenctl{}, this argues against attributing the measured \method{} advantage to online environment collection alone.

\subsection{Solver Steps and Cost}
\label{sec:solver}
\begin{figure}[!htb]
\centering
\includegraphics[width=0.5\linewidth]{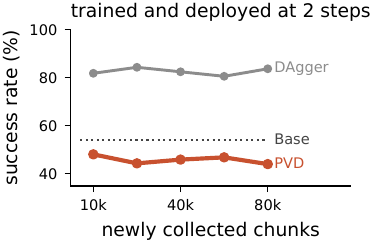}
\caption{Both students trained and deployed at two solver steps, ManiSkill seed 0. \method{} falls below the untrained Base at every checkpoint, while \daggerbase{} stays above $80\%$.}
\label{fig:twostep}
\end{figure}

The gain depends on the training step count, with both students trained and deployed at the same count. At eight steps \method{} leads by $+12.2$ points in seed 0 (82.5\% against 70.3\%) and by $+10.1$ over three seeds. At four steps it leads by $+2.2$ points at 80k (86.6\% against 84.4\%) and by $+2.2$ to $+5.9$ over five checkpoints. This pair was evaluated on a second node, where repeat evaluations of one checkpoint differ by 0.6 to 2.5 points. The \daggerbase{} teacher solves at eight steps in the main comparison and at four in the four- and two-step runs. Evaluated from the fixed training noise, the teacher reaches $86.6\%$ at eight steps and $85.6\%$ at four, so the \daggerbase{} labels come from a teacher at its reported level. Compared across the two nodes, \daggerbase{} trained at four steps is 10.9 points above \daggerbase{} trained at eight and deployed at four (73.4\%). The four-step-trained and eight-step-trained \method{} students differ by 1.6 points at four-step deployment on the same node (84.7\% against 86.3\%, Figure~\ref{fig:solver-matrix} in Appendix~\ref{app:extra}); the 84.7\% comes from the same four-step-trained 80k checkpoint that scored 86.6\% on the second node. At two steps the teacher itself reaches $34.1\%$. \method{}, whose zero-loss solution reproduces the teacher's solver states, stays at 44--48\% at every checkpoint, below the untrained Base's 54.1\% at two steps. \daggerbase{}, labeled by the teacher's four-step solver, stays above 80\% (Figure~\ref{fig:twostep}); the 80k gap is $-39.7$ points. Two-step deployment alone does not account for the failure, since \daggerbase{} deploys well there. 

Across deployment step counts, the eight-step-trained \method{} student on ManiSkill reaches 86.3\%, 85.6\%, 82.5\%, and 81.6\% at four, six, eight, and sixteen steps (Table~\ref{tab:deploy-grid} in Appendix~\ref{app:extra}). Moving deployment from four to eight steps lowers success rate by 3.8 points for both training step counts (Figure~\ref{fig:solver-matrix} in Appendix~\ref{app:extra}). On Meta-World, both seed-0 students train at five steps. \method{} reaches 66.4\%, 75.0\%, 49.6\%, and 55.8\% at four, five, eight, and ten steps. \daggerbase{} reaches 65.6\% at four and 65.2\% at five and eight. The Base's 55.0\% is measured at five steps only.

Both students use 640k teacher NFE per 80k chunks on ManiSkill and 400k on Meta-World. \daggerbase{} makes one sequential call per teacher solver step. \method{} batches a chunk's queries into one call and so makes $K$ times fewer teacher calls. \method{} still spends more full-node GPU-hours on all three benchmarks, $+17\%$ on ManiSkill, $+41\%$ on CALVIN, and $+25\%$ on Meta-World (Table~\ref{tab:resources} in Appendix~\ref{app:resources}). At matched GPU-hours on ManiSkill in seed 0, every \method{} checkpoint from 20k on exceeds every \daggerbase{} checkpoint up to 80k. The comparison holds at both deployment step counts (Table~\ref{tab:ckpt-cost} in Appendix~\ref{app:resources}). The \eightpt{} spends 81.91 GPU-hours and trails \method{} at every checkpoint except 10k at four-step deployment. 

\FloatBarrier
\section{Discussion}
\label{sec:conclusion}

Both procedures train a velocity predictor, but from different teacher targets: the \daggerbase{} baseline uses a sampled action chunk to construct a conditional flow-matching target, whereas \method{} uses the teacher's velocity at states visited by the student's solver. Under the matched protocol, \method{} wins in every seed on the primary metric, by about ten percentage points on ManiSkill, twelve on Meta-World MT50, and $0.18$ subtasks per CALVIN ABC-D chain on average. In the ManiSkill seed-0 ablation, the switch to teacher-velocity targets accounts for the larger share of this gap, and placement on the student's solver trajectory for a smaller one. 

The advantage has empirical and explanatory limits. On ManiSkill seed 0, it falls from $+12.2$ points with eight-step training and deployment to $+2.2$ at four steps and $-39.7$ at two (Section~\ref{sec:solver}). At eight and four steps \method{} comes within about two points of the teacher, $82.8\%$ (three-seed mean) against $84.4\%$ and $86.6\%$ (seed 0) against $87.2\%$, with the teacher values from the later evaluations on one node. At two steps, where the teacher's own solver reaches $34.1\%$, \method{} also fails and falls below the Base, consistent with the Meta-World drop at eight-step deployment (Table~\ref{tab:deploy-grid}). It needs a teacher whose solver works at that step count. Why the velocity label wins is open. Target variance does not explain the ManiSkill gain, since both targets have zero conditional variance there (Section~\ref{sec:identify}); \method{} also leads on Meta-World and CALVIN, where the action-chunk target has variance. Teacher and student share an architecture and size, so this study isolates the choice of label. It is limited to simulation, and \method{} uses fewer teacher calls but more total GPU-hours. Privileged teachers and real-robot transfer remain unevaluated.

\method{} supervises the student with the teacher's velocity responses at the student's own solver states during training. \daggerbase{} labels the states the student visits in the environment; \method{} does the same one level down, at solver states. At a different deployment step count, the student visits solver states that were never labeled; this is a distribution shift in solver states. Our hypothesis is that the labels constrain the student only where queries are dense and inside the teacher's reliable region. Both failures fit this hypothesis: the two-step grid labels only two solver states per chunk and lies outside the teacher's reliable region, where its own solver reaches $34.1\%$, and the Meta-World student trained at five steps meets unlabeled states at eight and falls below the Base. The same hypothesis predicts a weaker velocity label whenever the student's solver states fall outside the teacher's reliable region, as with a teacher of different lineage, a smaller student, or a privileged-input teacher. Jittered query times in training, off-grid velocity errors measured offline, and a student not initialized from the teacher's paired Base would test it.

\label{end:main}

\section*{Reproducibility Statement}
Both procedures share one fixed training protocol (Section~\ref{sec:protocol}) and one evaluation protocol per benchmark (Section~\ref{sec:experiments}). ManiSkill, CALVIN, and Meta-World numbers are taken from archived run reports with SHA256 hashes recorded in the artifact registry. The registry, the exact ManiSkill and CALVIN evaluation sets, the per-seed result tables, and the resource records will be released with the code. Public Base and teacher checkpoints are identified by repository and revision in the released configuration files. The figure-generation script reproduces every plot from the tabulated values.

\bibliographystyle{iclr2027_conference}
\bibliography{references}

\appendix
\clearpage
\FloatBarrier
\section{Resource Accounting}
\label{app:resources}
All training and evaluation runs use one node of the configuration in Table~\ref{tab:compute}. GPU-hours below are full-node GPU-hours, summed over the eight GPUs, as recorded in the run records.
\begin{table}[!htb]
\centering
\small
\caption{Compute environment shared by all runs.}
\label{tab:compute}
\begin{tabular}{ll}
\toprule
GPUs & $8\times$ NVIDIA RTX PRO 6000D, one node\\
CPU & Intel Xeon Platinum 8473C\\
Software & PyTorch 2.11.0 built against CUDA 13.0; NVIDIA driver 595.84, CUDA 13.2\\
\bottomrule
\end{tabular}
\end{table}
\begin{table}[!htb]
\centering
\caption{Resource accounting for the 80k protocol, seed 0; ManiSkill, CALVIN, and Meta-World blocks from top to bottom. NFE counts teacher network evaluations; executed calls reflect batching and sequential scheduling. The \veltgt{} queries the teacher for the action chunk and for eight velocities per chunk, hence its larger NFE. All runs use one eight-GPU node, so wall-clock time is one eighth of the GPU-hours. The \teacherbc{}'s teacher calls are its eight-step rollouts, made before the student is trained. Peak memory is the largest per-GPU allocation during training, in GiB; the Meta-World runs and the \teacherbc{} did not record it.}
\label{tab:resources}
\footnotesize
\setlength{\tabcolsep}{2.5pt}
\begin{tabular}{@{}lrrrrrr@{}}
\toprule
Variant & Chunks & Updates & NFE & Executed calls & GPU-h & Mem. (GiB)\\
\midrule
\daggerbase{} & 80k & 10k & 640k & 640k & 64.50 & 18.1\\
\teacherbc{} & 80k & 10k & 640k & 640k & 65.60 & --\\
Eight-point control & 80k & 10k & 640k & 640k & 81.91 & 19.1\\
\Veltgt{} & 80k & 10k & 1,280k & 720k & 82.07 & 18.1\\
\method{} & 80k & 10k & 640k & 80k (batched) & 75.50 & 19.1\\
\midrule
\daggerbase{} (CALVIN, $K{=}8$) & 80k & 10k & 640k & 640k & 45.46 & 18.1\\
\method{} (CALVIN, $K{=}8$) & 80k & 10k & 640k & 80k (batched) & 63.99 & 18.1\\
\midrule
\daggerbase{} (Meta-World, $K{=}5$) & 80k & 10k & 400k & 400k & 26.74 & --\\
\method{} (Meta-World, $K{=}5$) & 80k & 10k & 400k & 80k (batched) & 33.31 & --\\
\bottomrule
\end{tabular}
\end{table}

The other seeds cost the following, \daggerbase{} and \method{} respectively: ManiSkill seed 1, 64.72 and 76.84 GPU-hours; ManiSkill seed 2, 65.85 for \daggerbase{}, with the \method{} figure missing from the exported cost records; CALVIN seed 1, 43.18 and 61.04; CALVIN seed 2, 43.22 and 61.19; Meta-World seed 1, 26.47 and 33.72. The \frozenctl{} cost 11.23 GPU-hours to generate the shared buffer and 5.42 and 10.92 GPU-hours for the two 20k training runs. One Meta-World evaluation of one student takes under half a GPU-hour.

\begin{table}[!htb]
\centering
\caption{Cumulative training GPU-hours at each checkpoint for the seed-0 ManiSkill students, with the success rate of that checkpoint at four-step and eight-step deployment, in percent. GPU-hours are measured to the checkpoint's write time and therefore fall slightly short of the full-run totals in Table~\ref{tab:resources}.}
\label{tab:ckpt-cost}
\small
\begin{tabular}{r rrr rrr}
\toprule
 & \multicolumn{3}{c}{\daggerbase{}} & \multicolumn{3}{c}{\method{}}\\
\cmidrule(lr){2-4}\cmidrule(lr){5-7}
Checkpoint & GPU-hours & $K{=}4$ & $K{=}8$ & GPU-hours & $K{=}4$ & $K{=}8$\\
\midrule
10k & 8.5 & 70.6 & 67.2 & 10.0 & 80.6 & 78.8\\
20k & 16.6 & 80.3 & 72.2 & 19.3 & 87.8 & 82.8\\
40k & 32.3 & 78.4 & 71.6 & 37.8 & 84.1 & 81.6\\
60k & 48.2 & 72.5 & 69.1 & 56.4 & 88.4 & 85.0\\
80k & 64.3 & 73.4 & 70.3 & 75.3 & 86.3 & 82.5\\
\bottomrule
\end{tabular}
\end{table}

\FloatBarrier
\section{Training and Evaluation Settings}
\label{app:settings}

\begin{table}[!htb]
\centering
\caption{Shared training protocol and per-benchmark settings. The solver is forward Euler on a uniform grid in every run. Both students on a benchmark use the same values; only the supervision target differs. The learning rate, AdamW $\epsilon$, and clipping norm are those of RLinf's released $\pi_{0.5}$ ManiSkill PPO configuration, fixed before any evaluation and not tuned for either method.}
\label{tab:settings}
\footnotesize
\begin{tabular}{@{}>{\raggedright\arraybackslash}p{0.16\linewidth}>{\raggedright\arraybackslash}p{0.30\linewidth}>{\raggedright\arraybackslash}p{0.22\linewidth}>{\raggedright\arraybackslash}p{0.22\linewidth}@{}}
\toprule
Setting & ManiSkill-25 Main & CALVIN ABC-D & Meta-World MT50\\
\midrule
Tasks & 25 object-to-plate pick-and-place variants on ManiSkill3 \citep{tao2024maniskill3} & five-subtask language sequences, official D split \citep{mees2022calvin} & 50 manipulation tasks, ten variants each \citep{yu2019metaworld}\\
Base / teacher & RLinf $\pi_{0.5}$ SFT / RL-FlowSDE & RLinf $\pi_{0.5}$ CALVIN SFT / RL-FlowSDE & RLinf $\pi_{0.5}$ Meta-World SFT / RL-FlowSDE\\
Student initialization & public Base & public Base & public Base\\
Acting policy & current student only ($\beta=0$) & current student only ($\beta=0$) & current student only ($\beta=0$)\\
Student rollout solver & eight steps ($K{=}8$) & eight steps ($K{=}8$) & five steps ($K{=}5$)\\
Teacher query grid & $K{=}8$ (8 NFE per chunk) & $K{=}8$ (8 NFE per chunk) & $K{=}5$ (5 NFE per chunk)\\
Training rollout noise & one fixed vector for every chunk and seed: $H\times32$ values evenly spaced over $[-1,1]$ (\texttt{linspace}) & Gaussian, derived from the seed and the update & Gaussian, from a per-update seed\\
Evaluation rollout noise & Gaussian & Gaussian & Gaussian\\
Action horizon / executed prefix & 8 / 5 actions ($5\times7$) & 5 / 5 actions ($5\times7$) & 5 / 5 actions ($5\times4$)\\
Newly collected chunks / optimizer updates & 80,000 / 10,000 & 80,000 / 10,000 & 80,000 / 10,000\\
Global batch size & 8 & 8 & 8\\
Chunk reuse & none, each chunk used once & none, each chunk used once & none, each chunk used once\\
Optimizer & AdamW, lr $7.91\times10^{-6}$, $\beta=(0.9,0.95)$, $\epsilon=10^{-5}$, weight decay 0.01, gradient clip 1.0 & same as ManiSkill & same as ManiSkill\\
Trainable parameters & action expert only (208 tensors) & action expert only (208 tensors) & action expert only\\
Checkpoints & 10k, 20k, 40k, 60k, 80k chunks & 10k, 20k, 40k, 60k, 80k chunks; reported point 80k & 10k, 20k, 40k, 60k, 80k chunks; reported point 80k\\
Evaluation set & 320 fixed resets per checkpoint, $K{=}4$ and $K{=}8$; held-out reset set and stratified population set (three-seed means) & 1,000 official-D sequences, $K{=}8$ & 500 paired episodes, $K{=}5$; 160-action limit, stops on first success\\
Primary metric & \successonce{} & average successful sequence length & \successonce{}\\
Training seeds & 0, 1, 2 & 0, 1, 2 & 0, 1\\
Controls & eight-point, interpolant-velocity, frozen-rollout, two-step solver, teacher-rollout BC & main comparison only & deployment step count\\
\bottomrule
\end{tabular}
\end{table}

Flow time for the DAgger loss is drawn once per chunk as $s\sim\mathrm{Beta}(1.5,1)$ and $\tau=0.999\,(1-s)$, so most of the mass of $\tau$ lies near the noise end; one Gaussian $x_0$ is also drawn per chunk. The \eightpt{} and the \veltgt{} evaluate their targets at the eight solver-grid times $\tau_k=k/8$, $k=0,\dots,7$, which are the query times of \method{}. All eight points of a chunk share one $x_0$ and one $a^T$, so they lie on a single interpolant. Actions are normalized per dimension by the checkpoint's quantile statistics, $\tilde a=2\,(a-q_{01})/(q_{99}-q_{01}+10^{-6})-1$, and zero-padded to 32 dimensions. The DAgger loss is averaged over the valid entries of the chunk, with the padded dimensions excluded.

\begin{algorithm}[!htb]
\footnotesize
\caption{\method{} training step (one new chunk; batched in practice)}
\label{alg:pathopd}
\begin{algorithmic}[1]
\Require frozen teacher $v_T$, student $v_\phi$ initialized from Base, solver grid $\tau_0<\cdots<\tau_K$
\State observe $o^S$ from the current student's rollout; take the rollout noise $x_0^S$ (Table~\ref{tab:settings})
\For{$k=0,\dots,K-1$}
 \State $x_{k+1}^S \gets x_k^S+\Delta\tau_k\, v_\phi(o^S,x_k^S,\tau_k)$ \Comment{student's own solver, no gradient through the chain}
\EndFor
\State $\tilde v_k \gets \operatorname{sg}[v_T(o^S,x_k^S,\tau_k)]$ for all $k$ \Comment{one batched teacher query}
\State execute the chunk decoded from $x_K^S$ in the environment
\State $\mathcal{L}_{\mathrm{path}} \gets \frac{1}{K}\sum_{k}\|v_\phi(o^S,\operatorname{sg}[x_k^S],\tau_k)-\tilde v_k\|_2^2$; update $\phi$ by one AdamW step
\end{algorithmic}
\end{algorithm}

\begingroup\raggedright
Table~\ref{tab:settings} lists the shared training protocol and per-benchmark settings. The Meta-World runs use RLinf commit \texttt{bde6c918}. The Meta-World Base and teacher are the public Hugging Face releases \nolinkurl{RLinf/RLinf-Pi05-MetaWorld-SFT} and \nolinkurl{RLinf/RLinf-Pi05-MetaWorld-RL-FlowSDE}. The run records identify their weight files by SHA256 prefixes \texttt{6e877ae8e2c9c33a} and \texttt{e14684cd8e6938ec}, which match the released \texttt{model.safetensors} files. The seed-0 80k student checkpoints have prefixes \texttt{2af9fbf4052d70a0} for \daggerbase{} and \texttt{9625f3ee138c56dc} for \method{}. Each training rank sampled its own environment stream over all 50 tasks. Episodes ran until success, environment termination, or 160 actions, with no segment reset. Over 80,000 chunks, the \daggerbase{} and \method{} students completed 3,941 and 4,530 episodes in seed 0 and 3,956 and 4,572 in seed 1, respectively. Every task was visited at least 60 times per student and seed.\par
\endgroup

\FloatBarrier
\section{Additional Tables and Figures}
\label{app:extra}

\begin{figure}[!htbp]
\centering
\includegraphics[width=\linewidth]{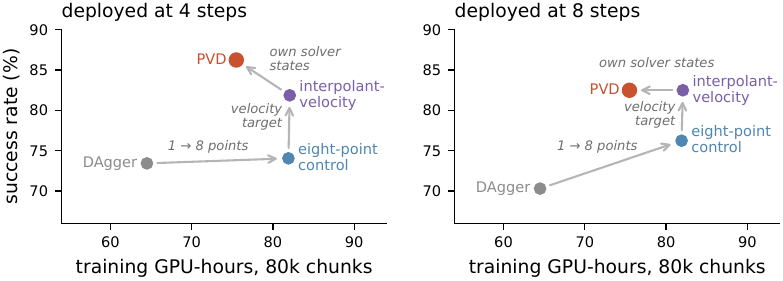}
\caption{Full-node training GPU-hours against success rate at 80k for the ManiSkill seed-0 sequence in Table~\ref{tab:chain}, with four-step (left) and eight-step (right) deployment. Each arrow names the factor changed from the preceding variant. Moving the velocity queries from interpolant states to the student's solver states lowers cost relative to the \veltgt{} because \method{} does not run the teacher's solver. \method{} nevertheless costs more than \daggerbase{} over the complete 80k run (Table~\ref{tab:resources} in Appendix~\ref{app:resources}).}
\label{fig:cost-success}
\end{figure}

\begin{figure}[!htb]
\centering
\includegraphics[width=\linewidth]{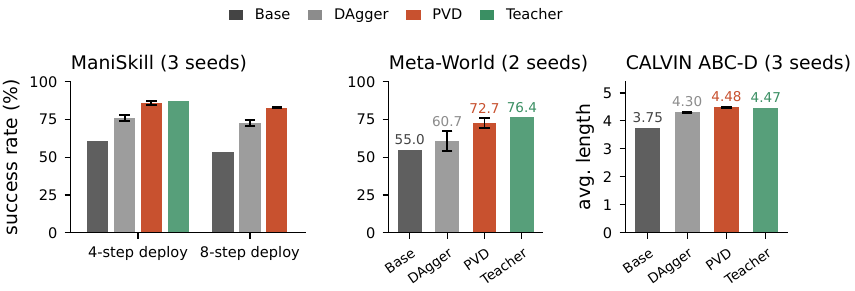}
\caption{Main result. Left: ManiSkill success rate at 80k on the original 320-reset evaluation set at four-step and eight-step deployment; the teacher bar is at four steps, and the teacher's eight-step value is $84.4\%$ (Table~\ref{tab:main}). Center: Meta-World MT50 success rate at 80k, five-step training and deployment. Right: CALVIN ABC-D average successful sequence length on the official-D evaluation set. Student bars are means over three seeds (two on Meta-World) with one standard deviation; Base and teacher are single frozen models.}
\label{fig:seed-effects}
\end{figure}

\begin{figure}[!htb]
\centering
\includegraphics[width=\linewidth]{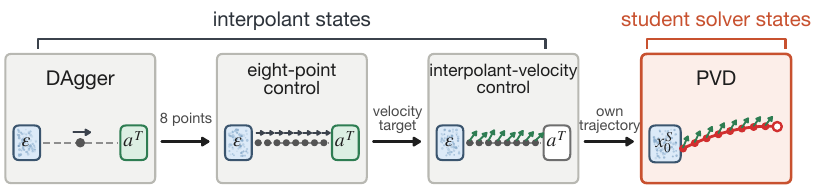}
\caption{Design of the one-factor ablations. Each arrow names the difference between neighbors, so the series \daggerbase{} $\to$ \eightpt{} $\to$ \veltgt{} $\to$ \method{} attributes the gain to point count, target type, and point location in turn. The first arrow also moves the interpolation times from the \daggerbase{} schedule to the solver grid $\tau_k=k/8$, which the \eightpt{} and the \veltgt{} share with \method{}. The order of the series is the order of analysis, not of importance. All four variants are on-policy in the environment; the first three evaluate the loss on the interpolant between a Gaussian sample $\varepsilon$ ($x_0$ in Section~\ref{sec:method}) and the teacher's chunk $a^T$, and only \method{} evaluates it on the student's own solver trajectory. Dark arrows: targets built from $a^T$; green arrows: teacher-velocity labels. A green $a^T$ box is the action-chunk label; a white one is only the end of the interpolant.}
\label{fig:controls-design}
\end{figure}

\begin{figure}[htb]
\centering
\includegraphics[width=\linewidth]{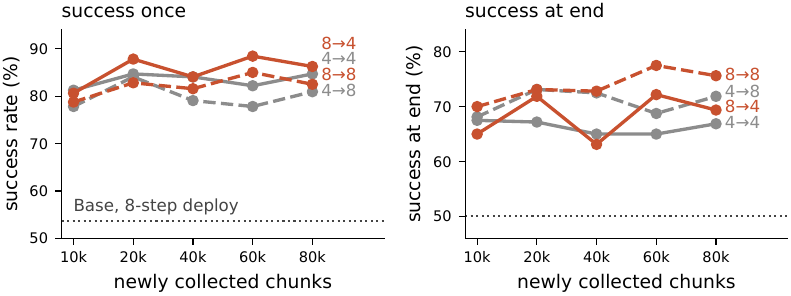}
\caption{Training and deployment step counts for \method{}, seed 0. Students trained at $K{=}4$ (gray) and $K{=}8$ (orange) are deployed at $K{=}4$ (solid) and $K{=}8$ (dashed). The left plot shows \successonce{} and the right plot \successend{}. Deploying at $K{=}8$ lowers \successonce{} and raises \successend{} for both students. At 80k, four- and eight-step training differ by 1.6 points in \successonce{} at either deployment step count.}
\label{fig:solver-matrix}
\end{figure}

\begin{figure}[htb]
\centering
\includegraphics[width=\linewidth]{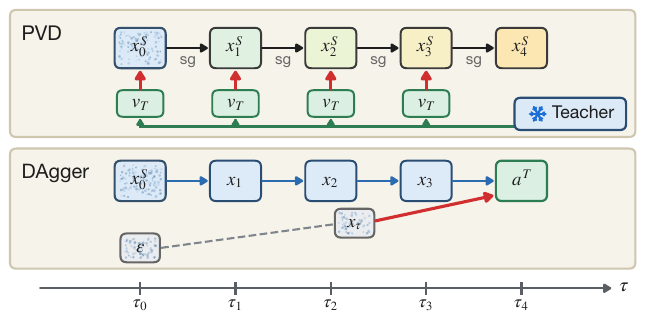}
\caption{Where the labels sit in solver time for one action chunk ($K=4$ shown; red arrows are labels). DAgger (bottom) runs the teacher's solver (blue arrows) from the student's initial noise $x_0^S$ and takes one label, the teacher's final chunk $a^T$. It uses $a^T$ as a conditional flow-matching target at one interpolant state $x_\tau$ between an independent Gaussian sample $\varepsilon$ and $a^T$, not at a student solver state. \method{} (top) takes $K$ labels, the teacher's velocity queried at each of the student's own states $x_k^S$, and applies each at that step; the states are detached (sg), so the loss is a sum of $K$ local terms with no gradient through the chain.}
\label{fig:timeline}
\end{figure}

\begin{figure}[htb]
\centering
\includegraphics[width=\linewidth]{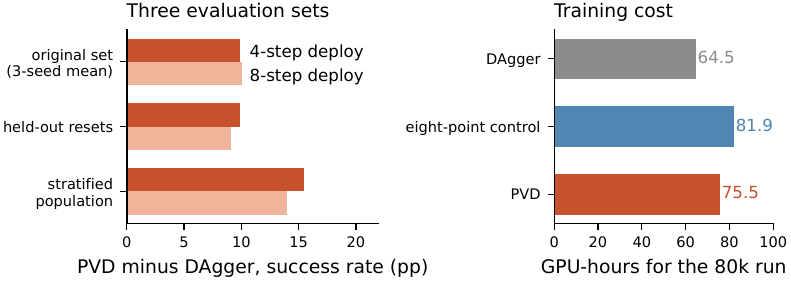}
\caption{The left plot shows \method{} minus \daggerbase{} \successonce{} at 80k on the three ManiSkill evaluation sets, each as a three-seed mean. The right plot shows full-node GPU-hours of the seed-0 80k ManiSkill run for each variant. \method{} costs more than \daggerbase{} and less than the \eightpt{}.}
\label{fig:evalsets-cost}
\end{figure}

\begin{figure}[!htb]
\centering
\includegraphics[width=0.92\linewidth]{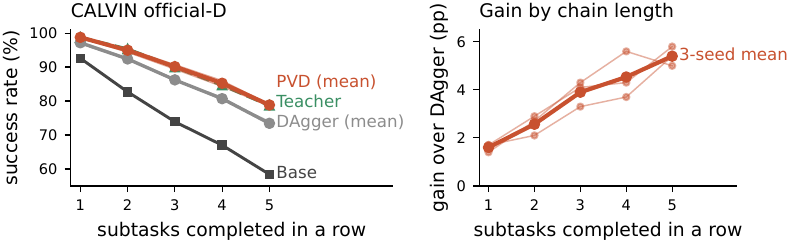}
\caption{CALVIN ABC-D official-D. The left plot shows the rate of completing the first $n$ subtasks in a row, for $n=1$ to $5$. Curves are Base, teacher, and the three-seed means of \daggerbase{} and \method{}, with per-seed curves in light color. The right plot shows the \method{} minus \daggerbase{} gain in that rate, per seed in light color and as the three-seed mean.}
\label{fig:calvin}
\end{figure}

Figures~\ref{fig:seed-effects},~\ref{fig:controls-design}, and~\ref{fig:timeline} show the main result, the control design, and both labels in solver time. For ManiSkill, this section gives per-seed differences (Table~\ref{tab:absolute}), control contrasts (Table~\ref{tab:controls}), the solver-step matrix (Figure~\ref{fig:solver-matrix}), evaluation sets with cost (Figure~\ref{fig:evalsets-cost}), and the cost and success of the ablation sequence (Figure~\ref{fig:cost-success}). Table~\ref{tab:deploy-grid} sweeps the deployment step count on ManiSkill and Meta-World. Tables~\ref{tab:ood} and~\ref{tab:ood-metaworld} give the ManiSkill out-of-distribution set and the Meta-World task-shift set. For CALVIN, this section gives per-seed values (Table~\ref{tab:calvin}), seed-0 paired chains (Table~\ref{tab:calvin-paired}), and success by chain position (Figure~\ref{fig:calvin}).

\begin{table}[htb]
\centering
\small
\caption{Per-seed \method{} minus \daggerbase{} differences at 80k on the original ManiSkill evaluation set, in percentage points, with an exploratory seed-level 95\% $t$ interval.}
\label{tab:absolute}
\begin{tabular}{llrrrrrc}
\toprule
& & \multicolumn{3}{c}{Per-seed difference} & & & \\
\cmidrule(lr){3-5}
Metric & Deploy & Seed 0 & Seed 1 & Seed 2 & Mean & SD & 95\% $t$ interval\\
\midrule
\successonce{} & $K{=}4$ & $+12.81$ & $+7.81$ & $+9.06$ & $+9.90$ & $2.60$ & $[+3.43,\;+16.36]$\\
\successonce{} & $K{=}8$ & $+12.19$ & $+9.06$ & $+9.06$ & $+10.10$ & $1.80$ & $[+5.62,\;+14.59]$\\
\midrule
\successend{} & $K{=}4$ & $+3.44$ & $-0.94$ & $-6.88$ & $-1.46$ & $5.18$ & $[-14.32,\;+11.40]$\\
\successend{} & $K{=}8$ & $+13.13$ & $+6.88$ & $+10.00$ & $+10.00$ & $3.13$ & $[+2.24,\;+17.76]$\\
\bottomrule
\end{tabular}
\end{table}

\begin{table}[!htb]
\centering
\small
\caption{Deployment step-count sweep, seed 0, 80k students, in percent. Top: Meta-World MT50, both students trained at five steps and deployed at four, five, eight, and ten steps on the same 500-episode evaluation set; Base $55.0$ and teacher $76.4$ at five steps; the ten-step point was run for \method{} only. Bottom: ManiSkill, the $K{=}8$-trained \method{} student deployed at four, six, eight, and sixteen steps on the original 320-reset evaluation set.}
\label{tab:deploy-grid}
\begin{tabular}{@{}lrrrr@{}}
\toprule
Meta-World, trained at $K{=}5$ & Deploy $K{=}4$ & $K{=}5$ & $K{=}8$ & $K{=}10$\\
\midrule
\daggerbase{} & $65.6$ & $65.2$ & $65.2$ & --\\
\method{} & $66.4$ & $75.0$ & $49.6$ & $55.8$\\
\midrule
ManiSkill, trained at $K{=}8$ & Deploy $K{=}4$ & $K{=}6$ & $K{=}8$ & $K{=}16$\\
\midrule
\method{}, \successonce{} & $86.3$ & $85.6$ & $82.5$ & $81.6$\\
\method{}, \successend{} & $69.4$ & $75.9$ & $75.6$ & $72.5$\\
\bottomrule
\end{tabular}
\end{table}

The per-seed Meta-World success rates averaged in Table~\ref{tab:main}, at five steps, are $65.2$ and $56.2$ for \daggerbase{} and $75.0$ and $70.4$ for \method{} in seeds 0 and 1, differences of $+9.8$ and $+14.2$ points. The Meta-World run reports also carry a difficulty-macro average: success rate is computed within four task groups of 28, 11, 6, and 5 tasks and the four group rates are averaged with equal weight, so the two small hard groups count more than in the episode-level success rate. The macro average uses the same per-episode success event and moves with success rate here: for the seed-0 \method{} student it is $57.8$, $67.1$, $37.1$, and $41.4$ at four, five, eight, and ten steps, against $44.6$ for Base and $70.2$ for the teacher at five steps.

\textbf{Details of the \teacherbc{}.} The teacher runs its own eight-step solver in the environment for 80,000 chunks and the environment executes the teacher's chunk. A student initialized from Base is then trained offline on those observations with the teacher's final action chunk as the label, for 10,000 updates under the same optimizer and trainable parameters as the two on-policy students. The offline student learns from a teacher that succeeds on $87.5\%$ of the evaluation set at four steps; a weaker teacher would supply a worse training set. Table~\ref{tab:chain} in the main text reports the \teacherbc{}'s success rate; on the seed-0 evaluation set at 80k it scores $77.50$ / $72.81$ \successonce{} and $71.88$ / $66.88$ \successend{} at $K{=}4$ / $K{=}8$.

\begin{table}[htb]
\centering
\caption{Ablations and controls: what each constrains and what remains open. Values are \successonce{} contrasts in percentage points on the seed-0 evaluation set; the basis (five-checkpoint mean or single checkpoint) is stated per row.}
\label{tab:controls}
\small
\begin{tabular}{>{\raggedright\arraybackslash}p{0.14\linewidth}>{\raggedright\arraybackslash}p{0.26\linewidth}>{\raggedright\arraybackslash}p{0.22\linewidth}>{\raggedright\arraybackslash}p{0.22\linewidth}}
\toprule
Control & Main contrast & What it constrains & What remains open\\
\midrule
\Eightpt{} & \method{} $-$ eight-point: $+9.50$ / $+7.63$ ($K{=}4$/$K{=}8$, five-ckpt mean); $+12.19$ / $+6.25$ (80k) & More supervised states alone & State location, target type, online collection\\
\Veltgt{} & interpolant-velocity $-$ eight-point: $+7.81$ / $+6.25$ (80k); \method{} $-$ interpolant-velocity: $+4.38$ / $0.00$ (80k) & At the same states, with zero target variance in both, the label switch carries part, not all, of the contrast & Cost not matched, state location\\
\Frozenctl{} & \method{} $-$ \daggerbase{}: $+7.81$ / $+15.63$ (20k) & Online collection is not necessary for the gain & Whether online collection still contributes in the main run\\
\teacherbc{} & \teacherbc{} $-$ \daggerbase{}: $+4.06$ / $+2.50$ (80k); \method{} $-$ \teacherbc{}: $+8.75$ / $+9.69$ (80k) & Student rollouts with the action-chunk label & Teacher quality on this evaluation set\\
\Twostep{} & \method{} $-$ \daggerbase{}: $-33.8$ to $-40.0$ (five checkpoints) & A gain at every solver step count & Internal cause, traces not retained\\
\bottomrule
\end{tabular}
\end{table}

\begin{table}[htb]
\centering
\caption{CALVIN ABC-D official-D results, 1,000 chains per model. Base and teacher are frozen and evaluated once. \method{} and \daggerbase{} are shown per training seed and as the three-seed mean.}
\label{tab:calvin}
\small
\begin{tabular}{llrrrrrr}
\toprule
& & & \multicolumn{5}{c}{Subtasks completed in a row, \%}\\
\cmidrule(lr){4-8}
Model & Seed & Avg. length & 1 & 2 & 3 & 4 & 5\\
\midrule
Base & -- & 3.746 & 92.6 & 82.7 & 73.9 & 67.0 & 58.4\\
\midrule
\daggerbase{} & 0 & 4.310 & 97.5 & 92.7 & 86.4 & 80.4 & 74.0\\
 & 1 & 4.290 & 96.9 & 92.3 & 86.1 & 80.6 & 73.1\\
 & 2 & 4.298 & 97.1 & 92.2 & 86.2 & 81.1 & 73.2\\
 & mean & 4.299 & 97.2 & 92.4 & 86.2 & 80.7 & 73.4\\
\midrule
\method{} & 0 & 4.500 & 98.9 & 95.4 & 90.7 & 86.0 & 79.0\\
 & 1 & 4.452 & 98.6 & 94.4 & 89.4 & 84.3 & 78.5\\
 & 2 & 4.486 & 98.8 & 95.1 & 90.3 & 85.4 & 79.0\\
 & mean & 4.479 & 98.8 & 95.0 & 90.1 & 85.2 & 78.8\\
\midrule
teacher & -- & 4.474 & 98.7 & 95.3 & 90.0 & 84.7 & 78.7\\
\bottomrule
\end{tabular}
\end{table}

\begin{table}[htb]
\centering
\small
\caption{Paired outcomes of the 1,000 official-D chains for CALVIN seed 0 at 80k. A chain counts as a success when all five subtasks are completed in a row. Rows are \daggerbase{} and columns \method{}; each pair shares its subtask sequence and initial state.}
\label{tab:calvin-paired}
\begin{tabular}{lrrr}
\toprule
& \method{} fails & \method{} succeeds & Total\\
\midrule
\daggerbase{} fails & 144 & 116 & 260\\
\daggerbase{} succeeds & 66 & 674 & 740\\
\midrule
Total & 210 & 790 & 1,000\\
\bottomrule
\end{tabular}
\end{table}

\begin{table}[htb]
\centering
\small
\caption{Out-of-distribution evaluation on ManiSkill, seed-0 students at 80k deployed at $K{=}8$, one evaluation seed. The conditions follow the $\pi_{\mathrm{RL}}$ ManiSkill protocol \citep{chen2026pirl}. They cover an unseen instruction, an image perturbation, held-out object sets with their training-set controls, and two position shifts. Cells are \successonce{} counts out of 50 episodes. The test-only row covers six conditions and 300 episodes and excludes the two training-set controls. The last row adds the two training-set controls, for a total of eight conditions and 400 episodes.}
\label{tab:ood}
\begin{tabular}{@{}llrrrr@{}}
\toprule
Condition & Type & Base & teacher & \daggerbase{} & \method{}\\
\midrule
instruct\_test & instruction & 25 & 44 & 34 & 46\\
vision\_image\_test & image & 30 & 34 & 43 & 35\\
multi\_carrot\_test & held-out carrot set & 4 & 10 & 5 & 16\\
multi\_carrot\_train\_control & training carrot set & 4 & 7 & 4 & 8\\
multi\_plate\_test & held-out plate set & 8 & 26 & 19 & 19\\
multi\_plate\_train\_control & training plate set & 9 & 20 & 7 & 18\\
position\_change\_to\_test & position shift & 12 & 20 & 14 & 19\\
position\_test & position, test set & 9 & 21 & 4 & 20\\
\midrule
Test-only, 6 conditions, \% of 300 & & 29.3 & 51.7 & 39.7 & 51.7\\
All 8 conditions, \% of 400 & & 25.3 & 45.5 & 32.5 & 45.3\\
\bottomrule
\end{tabular}
\end{table}

\begin{table}[htb]
\centering
\small
\caption{Task-shift evaluation, Meta-World, seed-0 students at 80k deployed at $K{=}5$: five ML45 held-out task names, 20 paired episodes each, \successonce{} counts. These tasks were in the MT50 training pool of every model, so the evaluation measures robustness on a task subset, not generalization to unseen tasks.}
\label{tab:ood-metaworld}
\begin{tabular}{@{}lrrrr@{}}
\toprule
Task & Base & teacher & \daggerbase{} & \method{}\\
\midrule
bin-picking-v3 & 4 & 7 & 3 & 8\\
box-close-v3 & 7 & 15 & 8 & 13\\
door-lock-v3 & 7 & 17 & 15 & 15\\
door-unlock-v3 & 7 & 16 & 11 & 15\\
hand-insert-v3 & 4 & 12 & 3 & 13\\
\midrule
All five, \% of 100 & 29.0 & 67.0 & 40.0 & 64.0\\
\bottomrule
\end{tabular}
\end{table}

\FloatBarrier
\section{Proof of Proposition~\ref{prop:local}}
\label{app:proof}
\begin{proposition}\label{prop:local}
Fix $o^S$, let $x^T_k$ be the teacher's own solver states from the student's noise on the same uniform grid, and let $r_k = v_\phi(o^S,x^S_k,\tau_k) - v_T(o^S,x^S_k,\tau_k)$, so that $\mathcal{L}_{\mathrm{path}} = \frac1K\sum_k \|r_k\|^2$ for one chunk. If $v_T(o^S,\cdot,\tau_k)$ is $L$-Lipschitz for every $k$, then $\|x^S_K - x^T_K\|^2 \le \frac{e^{2L}-1}{2L}\,\mathcal{L}_{\mathrm{path}}$ for any $K$, where the prefactor extends continuously to $1$ at $L=0$; an $L_D$-Lipschitz action decoder scales the bound by $L_D^2$. If every $r_k=0$, the two solver trajectories coincide.
\end{proposition}
Write $h=\Delta\tau_k=1/K$ and $C_K(L)=\frac1K\sum_{j=0}^{K-1}(1+L/K)^{2j}$. Let $E^S_k(x)=x+h\,v_\phi(o^S,x,\tau_k)$ and $E^T_k(x)=x+h\,v_T(o^S,x,\tau_k)$ be one student and one teacher solver step, so that $x^S_{k+1}=E^S_k(x^S_k)$ and $x^T_{k+1}=E^T_k(x^T_k)$ with $x^S_0=x^T_0=x_0$. Let $F_k=E^T_{K-1}\circ\cdots\circ E^T_k$ be the teacher's solver from step $k$ to the end, with $F_K$ the identity, so that $F_k=F_{k+1}\circ E^T_k$. The hybrid final state $y_k=F_k(x^S_k)$ lets the student take the first $k$ steps and the teacher the rest, so $y_0=x^T_K$ and $y_K=x^S_K$. Consecutive hybrids differ in one step:
\begin{equation*}
y_{k+1}-y_k=F_{k+1}\bigl(E^S_k(x^S_k)\bigr)-F_{k+1}\bigl(E^T_k(x^S_k)\bigr),\qquad
E^S_k(x^S_k)-E^T_k(x^S_k)=h\,r_k .
\end{equation*}
Each teacher step is $(1+hL)$-Lipschitz, so $F_{k+1}$, a composition of $K-1-k$ of them, is $(1+hL)^{K-1-k}$-Lipschitz and $\|y_{k+1}-y_k\|\le h\,(1+hL)^{K-1-k}\,\|r_k\|$. The hypothesis enters only through $E^T_1,\dots,E^T_{K-1}$. It is applied along teacher solves that start from student states and leave both solver trajectories, so it is stated for all $x$. Nothing is assumed about $v_\phi$. Telescoping from $y_0$ to $y_K$,
\begin{equation*}
\|x^S_K-x^T_K\|\le\sum_{k=0}^{K-1}h\,(1+hL)^{K-1-k}\,\|r_k\| ,
\end{equation*}
and the Cauchy--Schwarz inequality with weights $h$ gives, with $j=K-1-k$ in the first factor,
\begin{equation*}
\|x^S_K-x^T_K\|^2\le\Bigl(\sum_{k=0}^{K-1}h\,(1+hL)^{2(K-1-k)}\Bigr)\Bigl(\sum_{k=0}^{K-1}h\,\|r_k\|^2\Bigr)=C_K(L)\,\mathcal{L}_{\mathrm{path}} .
\end{equation*}
The uniform grid makes the weights $h$ equal the loss weights $1/K$. The stop-gradients leave the loss value unchanged, so the right side is the training loss as computed. If $D$ maps $x_K$ to the executed chunk and $\|D(x)-D(x')\|\le L_D\|x-x'\|$, the executed chunks obey the same bound times $L_D^2$. The argument is the standard error propagation for one-step solvers \citep{hairer1993solving}, with the teacher's solver in place of the exact flow.

If every $r_k=0$, each student step is a teacher step, $x^S_{k+1}=E^T_k(x^S_k)$, and induction from $x^S_0=x^T_0$ gives $x^S_k=x^T_k$ for every $k$; this part needs no Lipschitz hypothesis. For $K\ge2$, equal final states do not imply zero loss. The query times $\tau_k$ are distinct, so a smooth student field can take any value at each $(x^S_k,\tau_k)$. Choose the first $K-1$ values freely and set $v_\phi(o^S,x^S_{K-1},\tau_{K-1})=(x^T_K-x^S_{K-1})/h$: the student lands on $x^T_K$ from any intermediate states, with a positive loss whenever they leave the teacher's solver trajectory.

Average the bound over the noise $x_0$ at fixed $o^S$. The shared noise is a coupling of the two chunk distributions at $o^S$, so their squared 2-Wasserstein distance is at most $L_D^2\,C_K(L)$ times the expected loss. Averaging over $o^S$ as well needs one $L$ for all observations.

For $L>0$ the geometric sum gives $C_K(L)=\bigl((1+L/K)^{2K}-1\bigr)/(2L+L^2/K)$. The numerator increases with $K$ and the denominator decreases, so $C_K(L)$ increases with $K$: $C_1=1$, $C_2=1+L/2+L^2/8$, and $C_K(L)\to(e^{2L}-1)/(2L)$, the constant the same argument gives for the exact flow. This limit is the constant stated in Proposition~\ref{prop:local}, which therefore holds for every $K$. Of all $K\ge2$, the two-step solver has the smallest constant per unit of loss. The bound does not predict the two-step failure of Section~\ref{sec:solver}.

\FloatBarrier
\section{Paired Rollouts}
\label{app:rollouts}
\begin{figure}[!htbp]
\centering
\includegraphics[width=\linewidth]{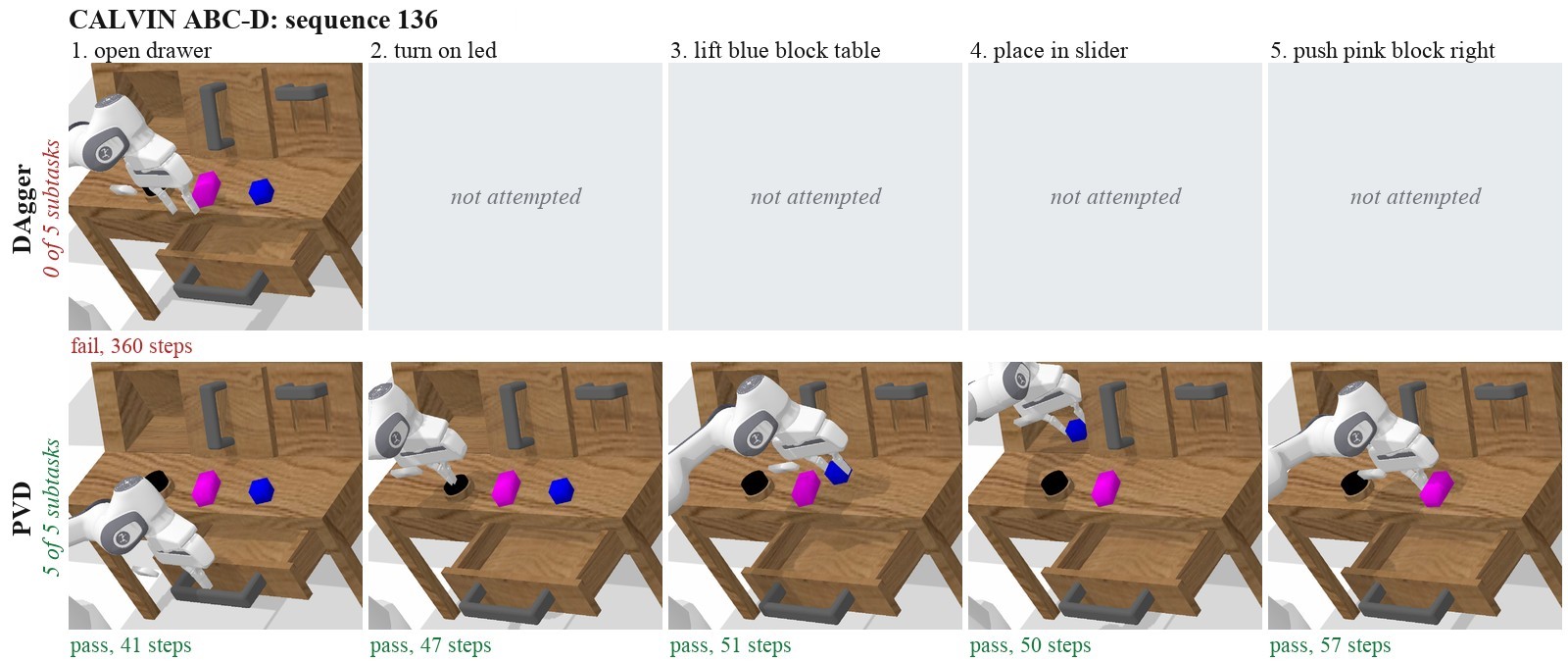}
\caption{One CALVIN ABC-D chain, official-D sequence 136, seed-0 students at 80k. Both start from the same initial state with the same five instructions. Each frame is the last of its subtask. \daggerbase{} fails the first subtask at the 360-action limit and the chain stops. \method{} completes all five.}
\label{fig:rollout-calvin}
\end{figure}

\begin{figure}[!htbp]
\centering
\includegraphics[width=0.88\linewidth]{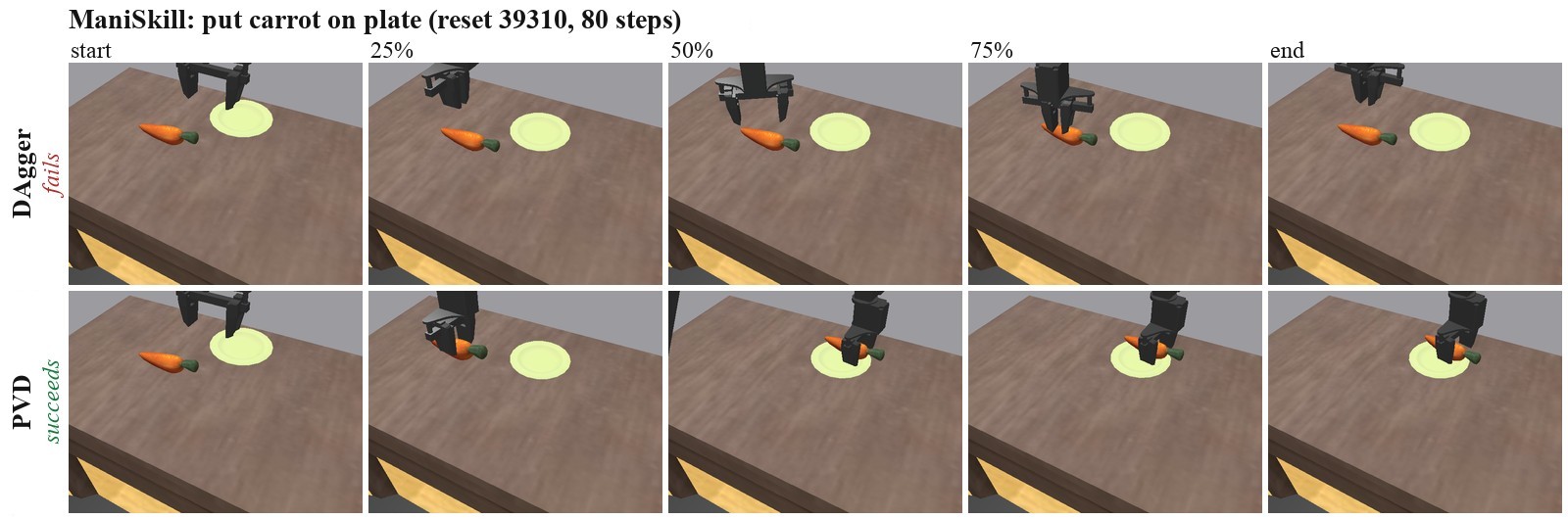}\\[4pt]
\includegraphics[width=0.88\linewidth]{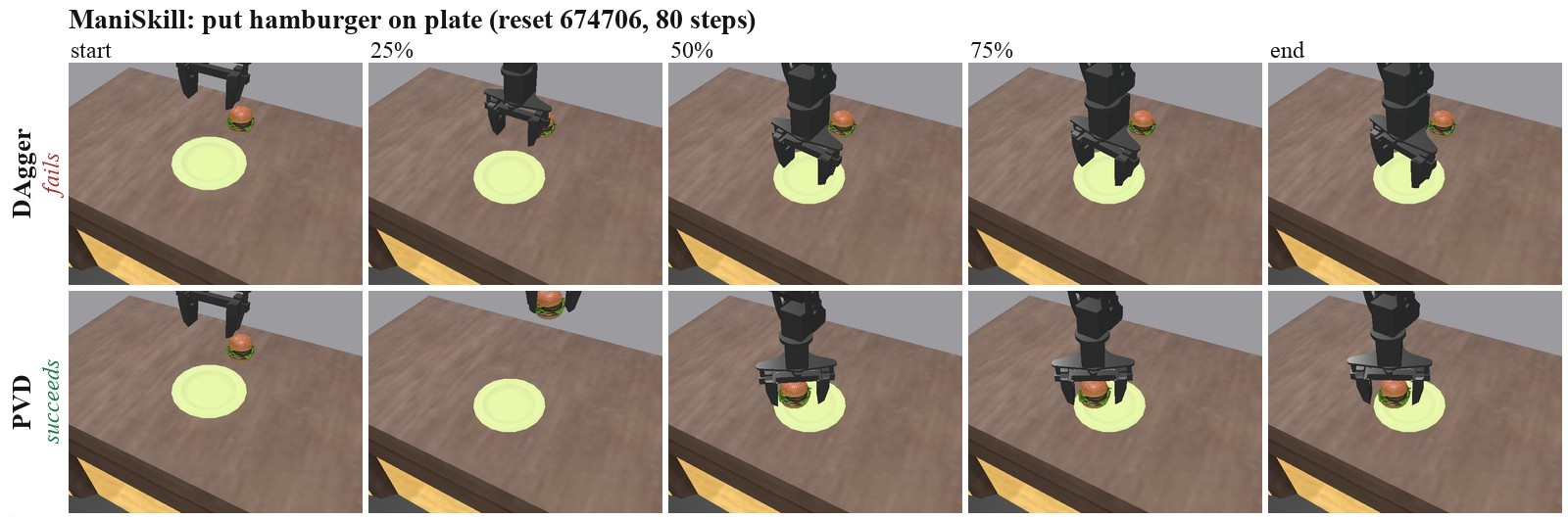}\\[4pt]
\includegraphics[width=0.88\linewidth]{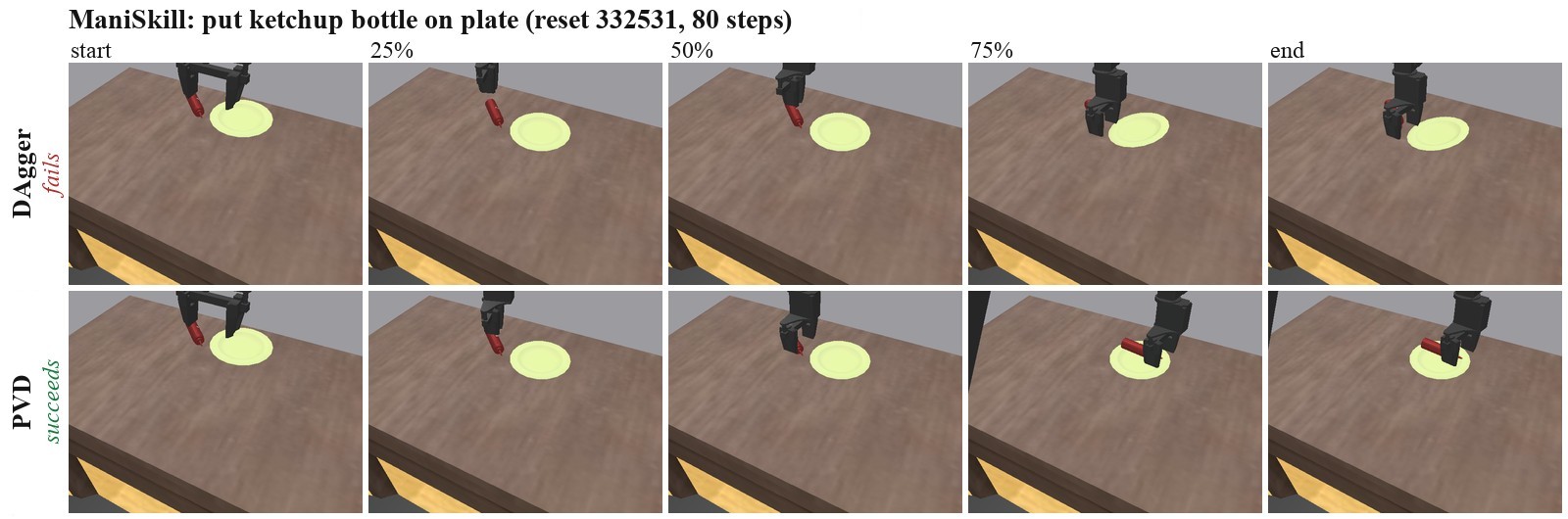}\\[4pt]
\includegraphics[width=0.88\linewidth]{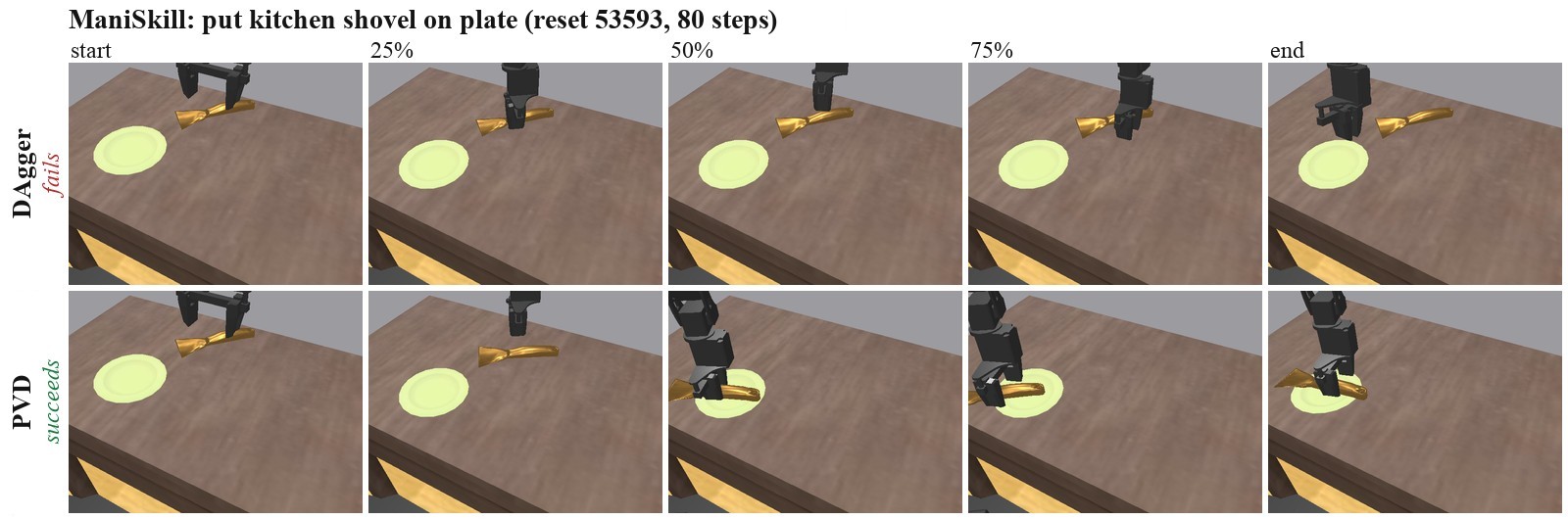}\\[4pt]
\includegraphics[width=0.88\linewidth]{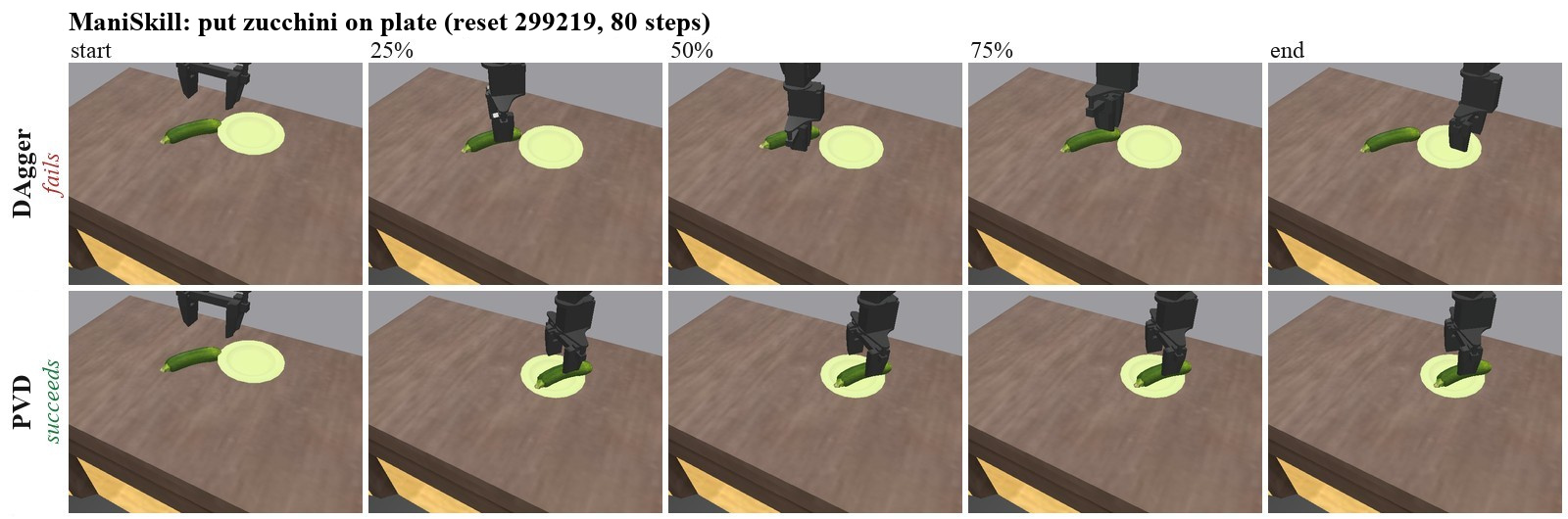}
\caption{ManiSkill-25 Main, five paired rollouts at eight-step deployment: carrot, hamburger, ketchup bottle, kitchen shovel, and zucchini onto the plate. Each pair shares its reset id.}
\label{fig:rollout-ms}
\end{figure}

\begin{figure}[!htbp]
\centering
\includegraphics[width=0.9\linewidth]{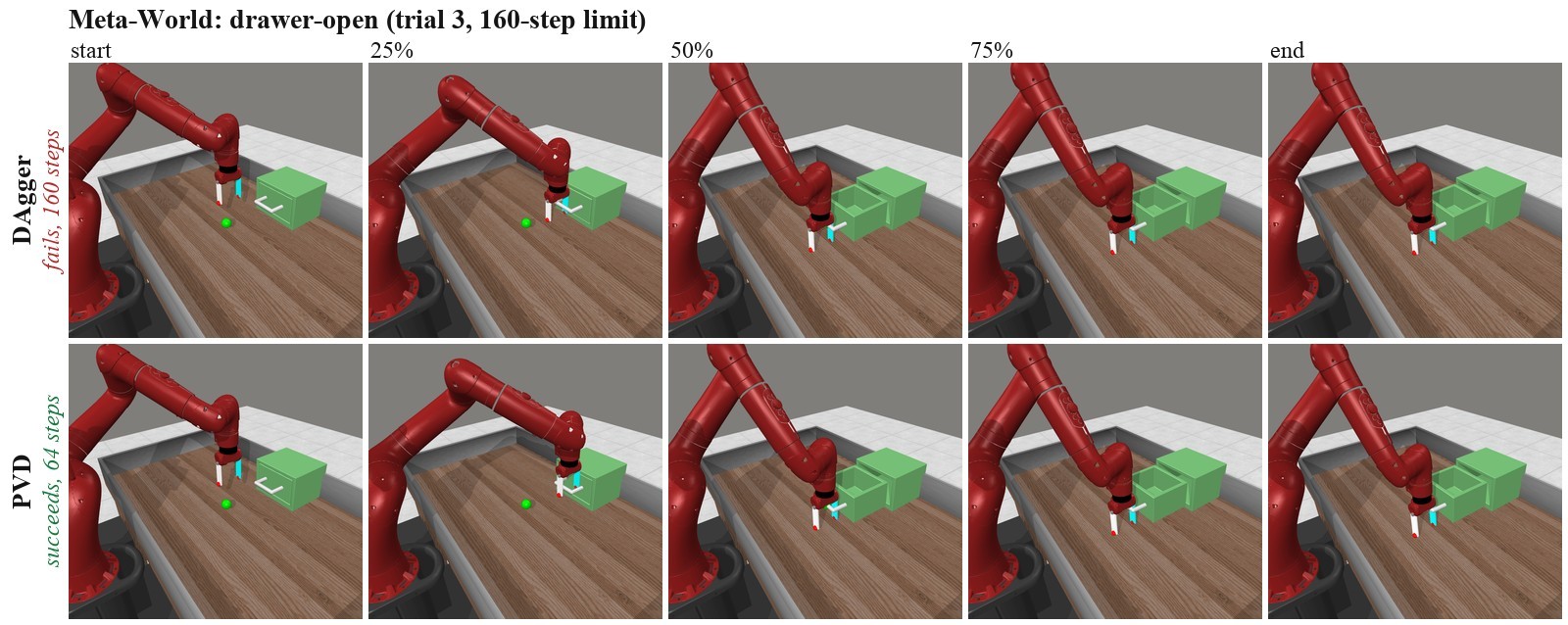}\\[4pt]
\includegraphics[width=0.9\linewidth]{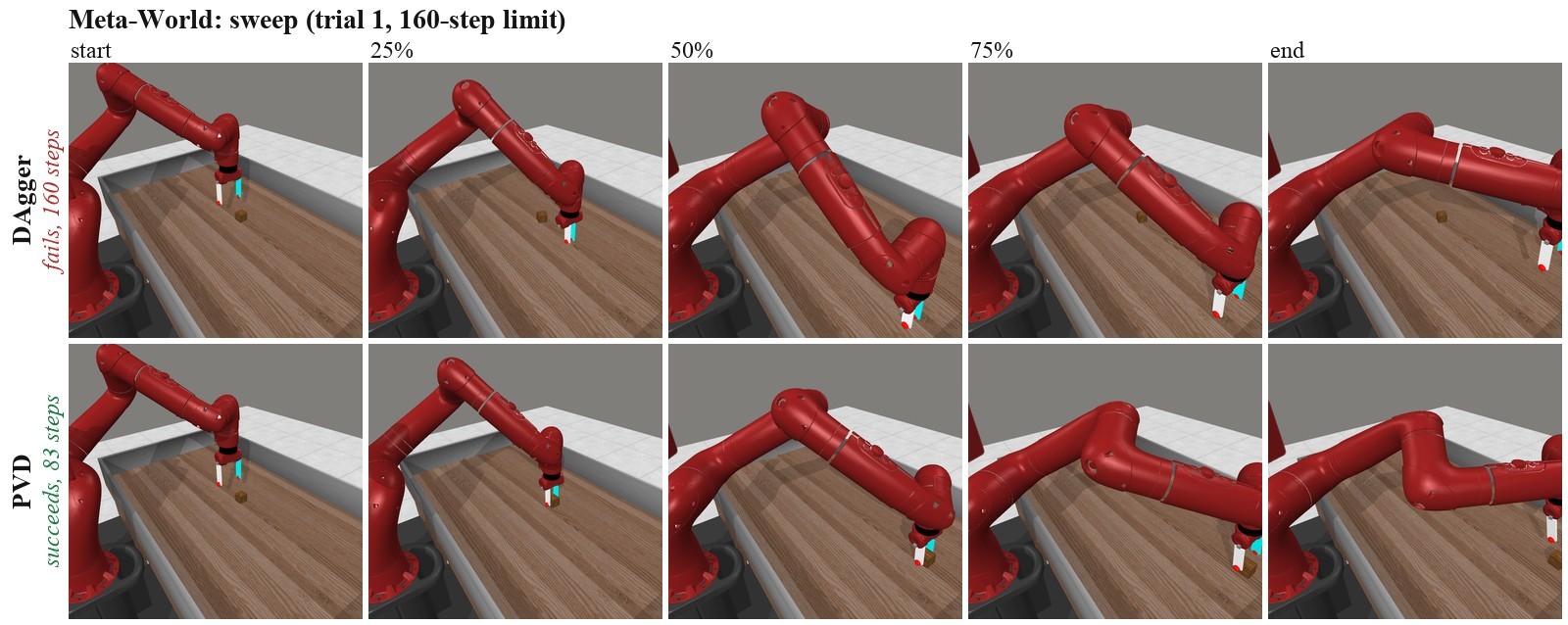}\\[4pt]
\includegraphics[width=0.9\linewidth]{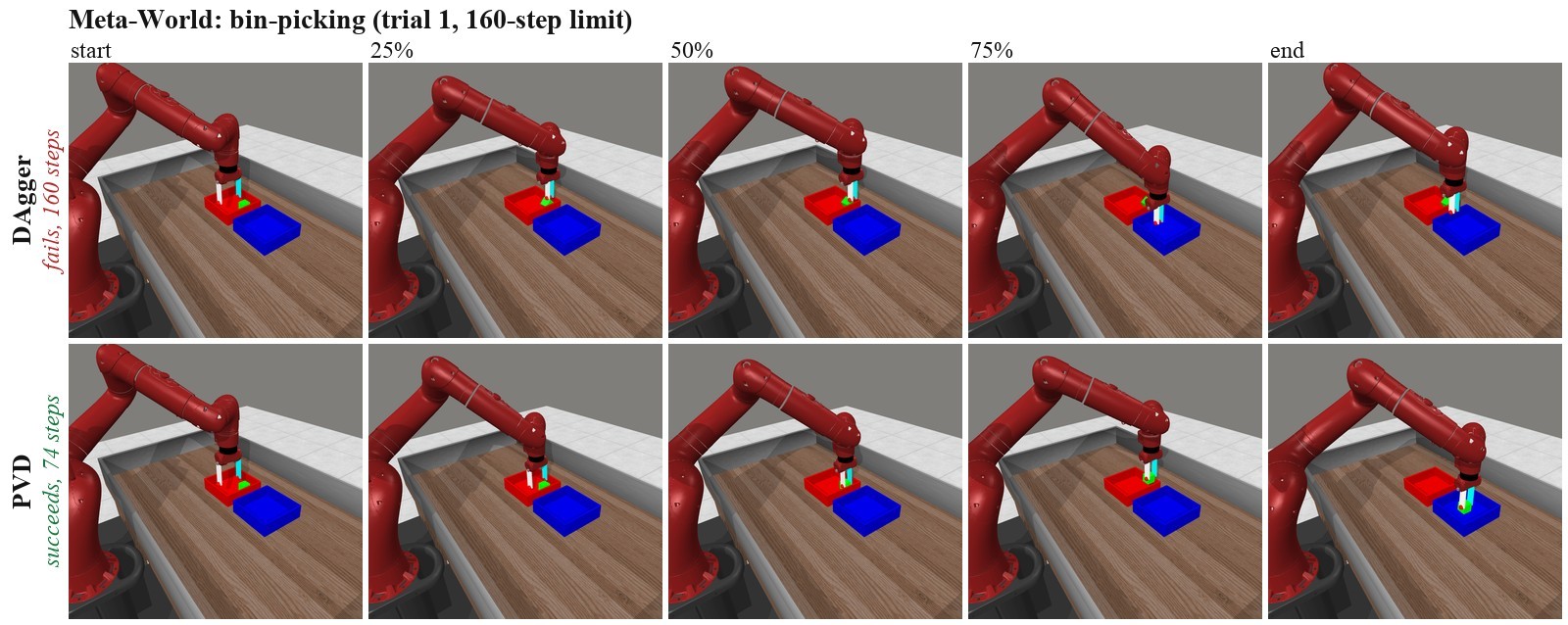}\\[4pt]
\includegraphics[width=0.9\linewidth]{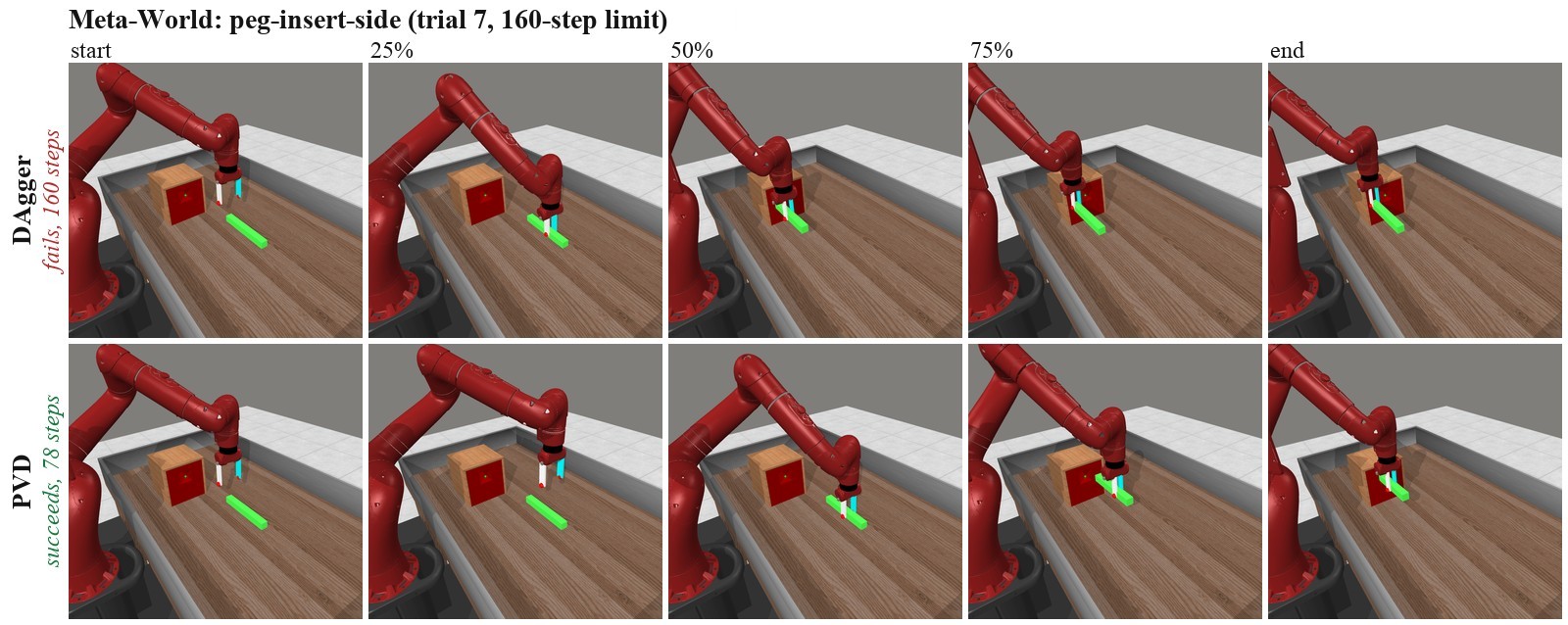}
\caption{Meta-World MT50, four paired rollouts at five-step deployment: drawer-open, sweep, bin-picking, and peg-insert-side. An episode ends at the first success or at 160 actions, so the \method{} rows span fewer actions.}
\label{fig:rollout-mw}
\end{figure}

\begin{figure}[!htbp]
\centering
\includegraphics[width=0.85\linewidth]{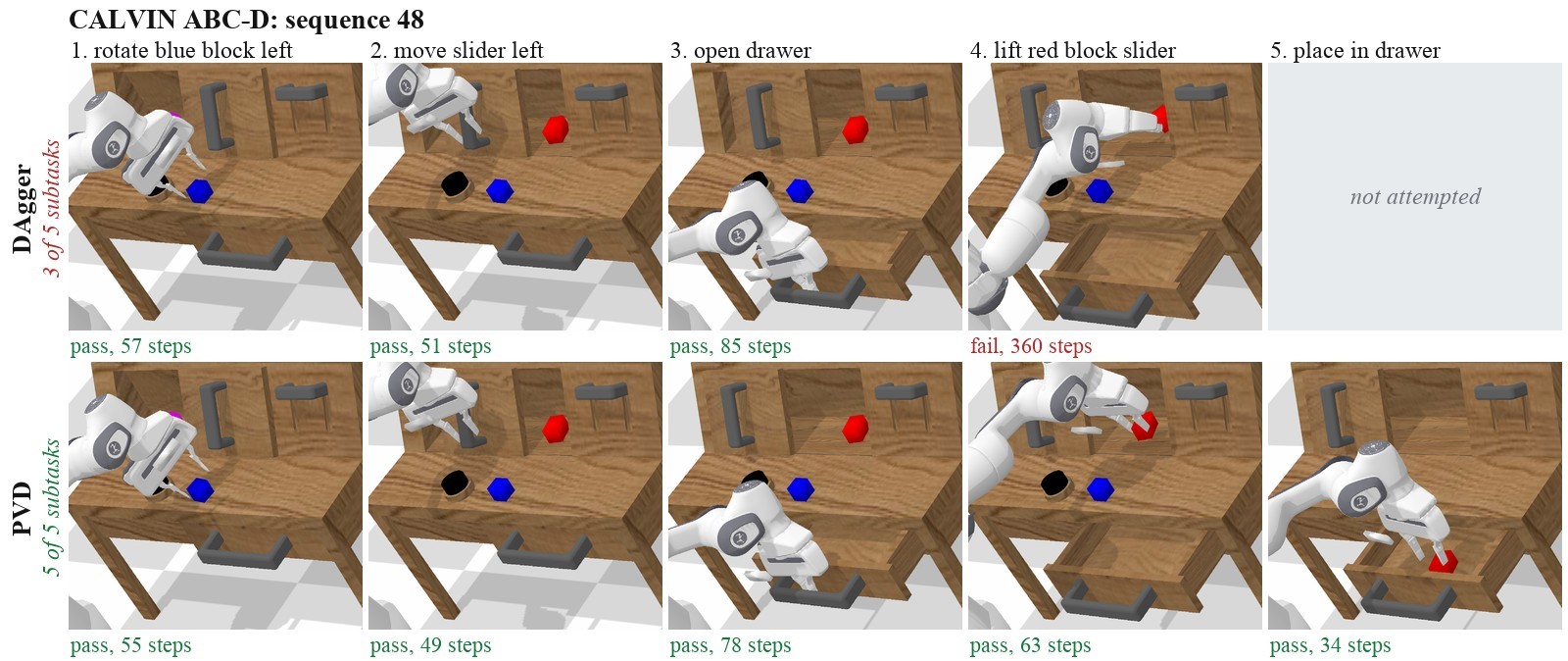}\\[4pt]
\includegraphics[width=0.85\linewidth]{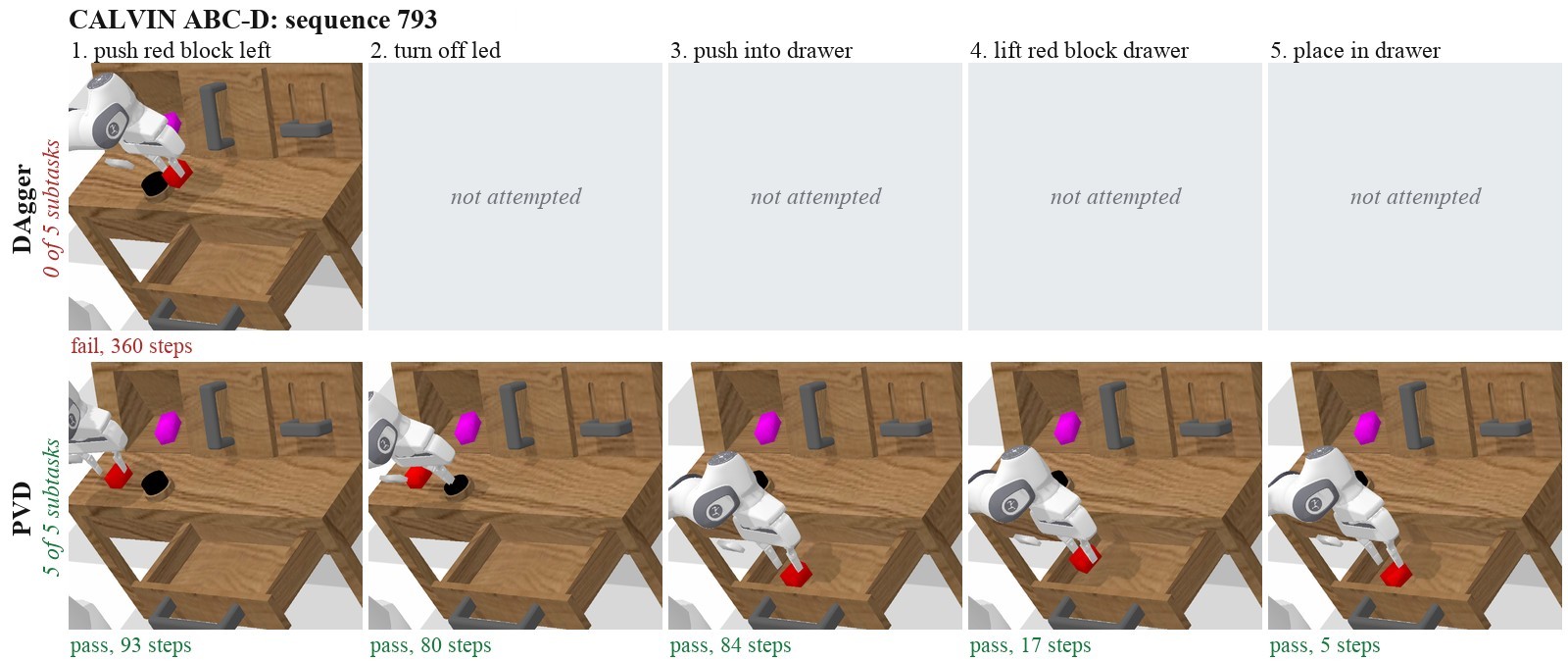}\\[4pt]
\includegraphics[width=0.85\linewidth]{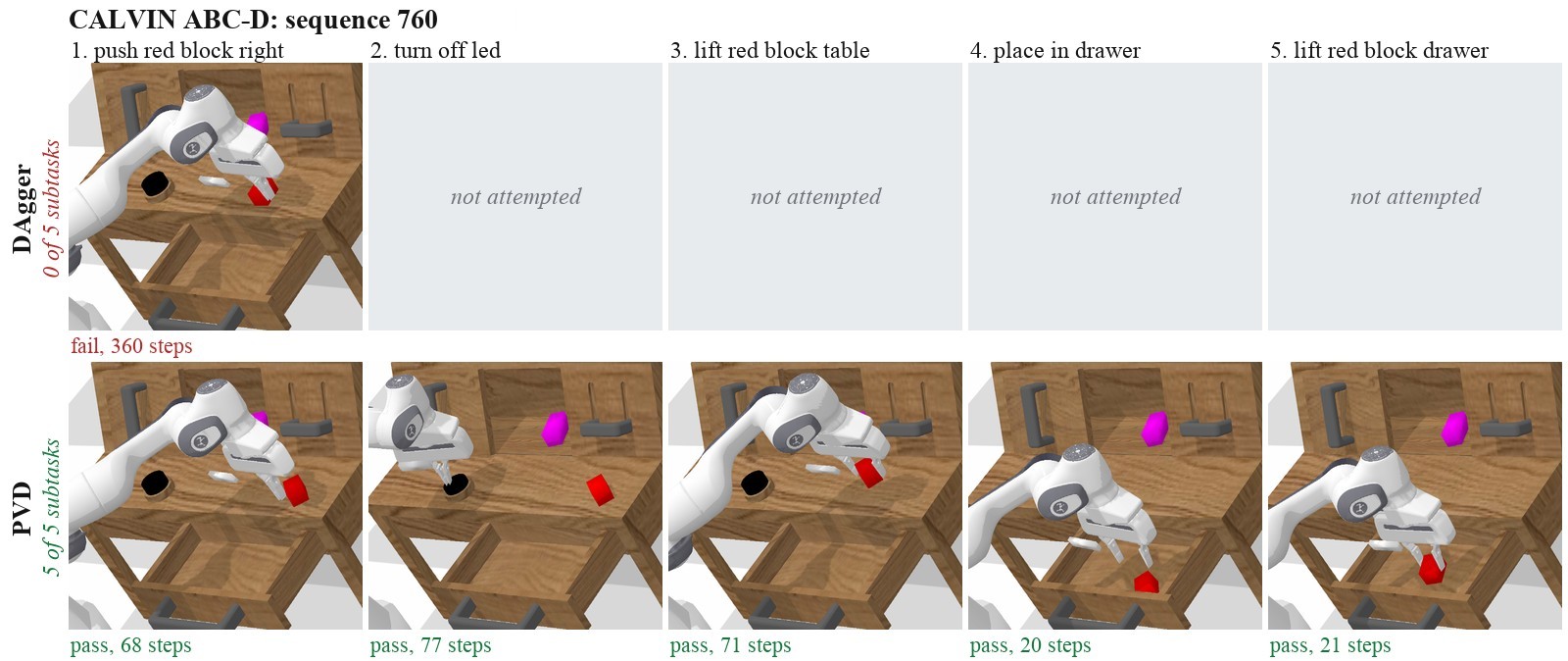}\\[4pt]
\includegraphics[width=0.85\linewidth]{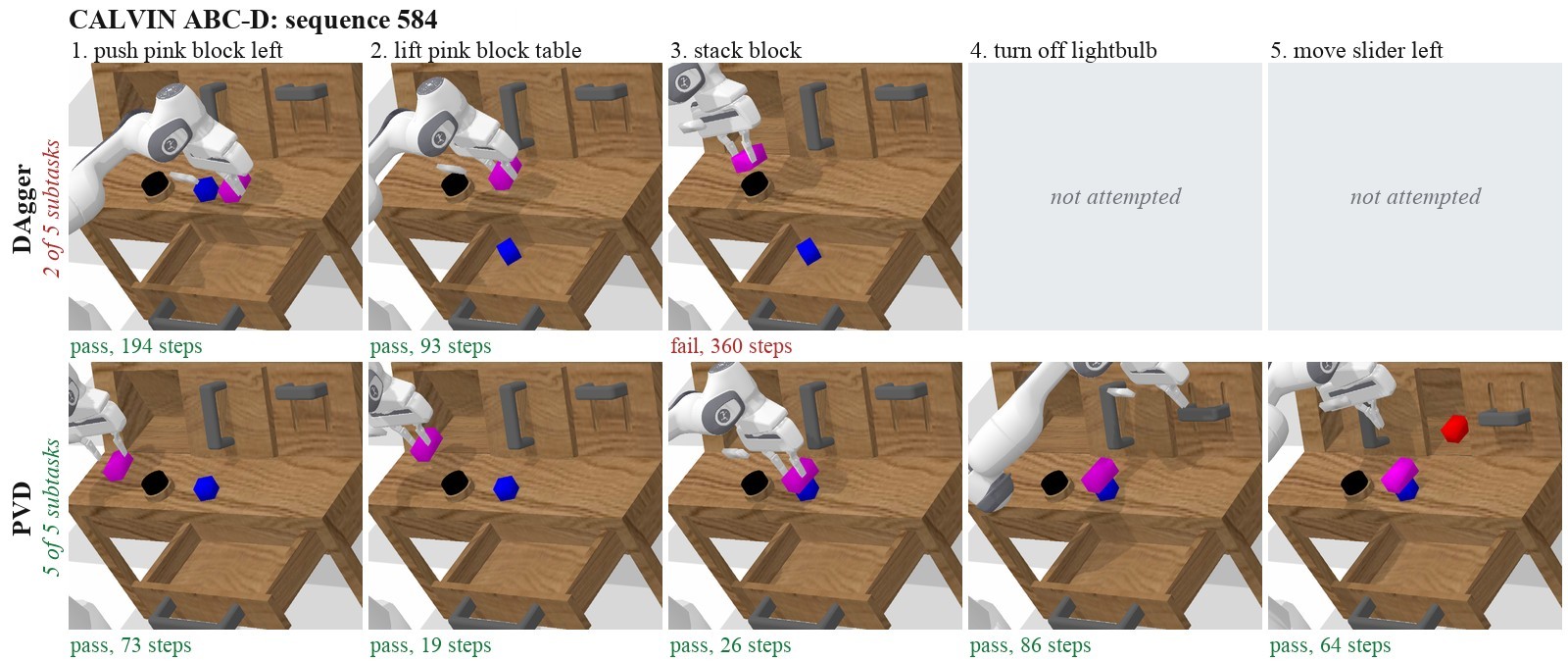}
\caption{CALVIN ABC-D, four paired five-subtask chains at eight-step deployment, official-D sequences 48, 793, 760, and 584. Gray cells are subtasks not run because the chain had already failed.}
\label{fig:rollout-cv}
\end{figure}

Each strip pairs the seed-0 \daggerbase{} and \method{} students at 80k on one evaluation episode. The two rollouts start from the same reset and, on CALVIN, follow the same five instructions. Frames are taken from the recorded rollouts through the evaluation camera. On ManiSkill and Meta-World they are the start, quarter, half, three-quarter, and end of each rollout, and the ManiSkill frames are cropped to the tabletop. On CALVIN each frame is the last of its subtask, and subtasks after a failure are not run. Students are deployed at eight steps on ManiSkill, five on Meta-World, and eight on CALVIN. The episodes shown are ones on which \method{} succeeds and \daggerbase{} fails. The counts in both directions are: on CALVIN seed 0, 116 chains succeed under \method{} alone and 66 under \daggerbase{} alone (Table~\ref{tab:calvin-paired}); on Meta-World over both seeds, 179 and 59 of the 1,000 paired episodes (Section~\ref{sec:metaworld}). Figures~\ref{fig:rollout-ms} to~\ref{fig:rollout-cv} hold thirteen strips; the fourteenth is Figure~\ref{fig:rollout-calvin}.

\end{document}